%% file: main.tex
\pdfoutput=1
\documentclass[10pt,twocolumn,letterpaper]{article}

\usepackage[pagenumbers]{cvpr}
\makeatletter
\def\@maketitle{\newpage\null\vskip 8pt
  \begin{center}{\Large \bf \@title \par}\vspace*{12pt}{\large\lineskip .5em
  \begin{tabular}[t]{c}\@author\end{tabular}\par}\vskip 5pt\end{center}}
\makeatother

\input{preamble}

\definecolor{cvprblue}{rgb}{0.21,0.49,0.74}
\usepackage[pagebackref,breaklinks,colorlinks,allcolors=cvprblue]{hyperref}

\title{ActiveBench: Benchmarking Indoor Active Reconstruction\\in a World That Does Not Wait}
\author{
Liming Kuang\textsuperscript{1,2} \,
Yordanka Velikova\textsuperscript{1,2} \,
Luca Collorone\textsuperscript{1,2} \, \\
Arthur Moreau\textsuperscript{3} \,
Eduardo P\'erez-Pellitero\textsuperscript{3} \,
Benjamin Busam\textsuperscript{1,2}
\\
\textsuperscript{1}Technical University of Munich \quad
\textsuperscript{2}Munich Center for Machine Learning
\\
\textsuperscript{3}Huawei Noah's Ark Lab, London, UK
\\
{\tt\small \{liming.kuang, b.busam\}@tum.de}
}

\begin{document}
\twocolumn[{%
\renewcommand\twocolumn[1][]{#1}%
\maketitle
\begin{center}
\includegraphics[width=0.9\textwidth]{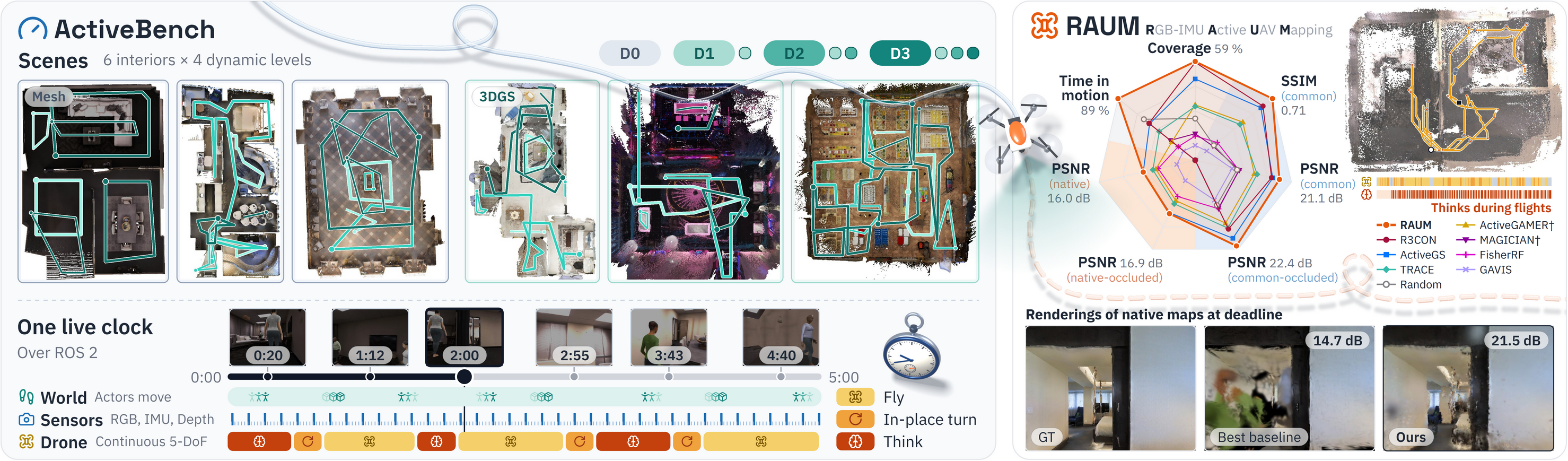}
\captionof{figure}{\textbf{ActiveBench and \method{}.}
\emph{Left:} \textbf{ActiveBench} is an extendable benchmark platform for active reconstruction methods. It entails four dynamic levels and one live clock on which the world, the sensors, and the drone run.
\emph{Right:} Our proposed RGB-IMU-only active reconstruction method \textbf{\method{}}.
}
\label{fig:teaser}
\end{center}%
\vspace{-0.5em}
}]
\begingroup\renewcommand\thefootnote{}\footnotetext{Project page: \url{https://stevenlk.xyz/activebench}.}\endgroup
\input{sec/0_abstract}
\input{sec/1_intro}
\input{sec/2_related_work}
\input{sec/3_activebench}
\input{sec/4_raum}
\input{sec/5_experiments}
\input{sec/6_conclusion}
{
    \small
    \bibliographystyle{ieeenat_fullname}
    \bibliography{main}
}

\input{sec/X_suppl}

\end{document}

%% file: preamble.tex
\usepackage{microtype}

\usepackage{multirow}
\usepackage{array}
\usepackage{colortbl}
\definecolor{gtpose}{RGB}{253,236,215}
\definecolor{gtdepth}{RGB}{226,237,251}
\definecolor{gtbox}{RGB}{226,244,231}
\newcommand{\yes}{\textcolor[rgb]{0.08,0.53,0.24}{\checkmark}}
\newcommand{\partly}{\textcolor[rgb]{0.90,0.62,0.00}{\raisebox{0.05ex}{\scalebox{0.72}{$\bigcirc$}}}}
\newcommand{\method}{RAUM}

%% file: sec/0_abstract.tex
\begin{abstract}
Active 3D reconstruction has advanced quickly, yet most methods are developed and compared under favorable assumptions about the environment, sensing, and the clock: scenes are static with known bounds, camera poses and depth are provided, and budgets omit in-place rotation or planning time.
However, in deployment, how a method spends its time matters as much as how it selects views.
We introduce ActiveBench, a simulation benchmark with unknown scene bounds, explicit sensing contracts, dynamic distractors and a shared live clock. The world, sensors, and drone remain active during compute, turn, and flight.
To show this setting can be solved without privileged inputs, we introduce \method{}, to our knowledge the first RGB-IMU-only active reconstruction reference system that plans while it flies.
Across 648 flights with identical compute and time budgets, \method{} achieves the highest average PSNR and scene coverage, despite baselines receiving ground-truth poses and depth. Its thinking overhead is 7--98$\times$ lower than that of the prior methods.
\end{abstract}

\vspace{-1em}

%% file: sec/1_intro.tex
\section{Introduction}
\label{sec:intro}

Active 3D reconstruction extends classic 3D reconstruction with next action prediction.
Despite recent progress~\cite{jin2025activegs,chen2025activegamer,li2026magician,zheng2026trace,jiang2024fisherrf,xue2026gavis,jin2026r3recon}, active 3D reconstruction is commonly evaluated under assumptions that may not hold in practice: (i) scenes are assumed to be static with known bounds; (ii) camera poses and depth are given by the simulator or by an external tracking system; (iii) in-place rotation, and in some cases, planning, are not accounted for.
Budgets are either counted in steps~\cite{chen2025activegamer,li2026magician,xue2026gavis}, which ignores thinking overhead, or derived solely from the path length~\cite{jin2025activegs,jin2026r3recon,zheng2026trace}.

In real-world deployments, lightweight drones must reconstruct environments of unknown extent while operating among moving objects. They must estimate their own camera poses, and payload and power constraints limit the use of dedicated depth sensors~\cite{floreano2015drones}. Planning latency further reduces the time available for exploration: a planner requiring ten seconds per decision forces the drone either to hover during computation or to continue operating on potentially outdated observations.
These conditions motivate evaluating reconstruction methods not only by their view selection, but also by how effectively they use the available time.

To enable evaluation under realistic constraints, we introduce \textbf{ActiveBench}, an extendable benchmark that removes the need for all three assumptions (Fig.~\ref{fig:teaser}).
ActiveBench contains six indoor scenes---three mesh-based and three 3DGS---each with four levels of dynamic activity of moving people and objects.
By default, no method is given the bounds of the scene, and each method declares the sensors and simulator services it uses.
Most importantly, the world, the sensors, and the drone run on one live clock.
Thinking, turning, and flying therefore all cost the same, one second per second.
As streaming perception advocates for real-time systems~\cite{li2020streaming}, we design ActiveBench with hardware-in-the-loop: a method is charged the time that its computation takes on the computer at hand.
To disentangle acquisition quality from the reconstruction pipeline, we reconstruct the collected images with ground-truth depth and poses on a common 3DGS backend. Then we evaluate both the common reconstruction and optionally the method's own map.
We also introduce the thinking overhead $W$, which measures how many seconds a method waits for every second it moves.

To show that this setting can be solved without privileged inputs, we introduce \textbf{\method{}}, an RGB-IMU-only reference system for active reconstruction.
\method{} combines visual–inertial estimation, motion-aware Gaussian mapping, and asynchronous planning to reconstruct unknown environments while remaining in motion.
We evaluate \method{}, seven existing methods, and a random walk in 648 flights on ActiveBench.
An accurate scene box alone is found to be crucial to the performance of some baselines, and the native map of \method{} is directly usable when the flight ends.
Although all other methods rely on ground-truth poses and depth, \method{} achieves on average the best coverage rate and reconstruction quality of all methods.

In summary, our main contributions are as follows:
\begin{itemize}
    \item We introduce \textbf{ActiveBench}, a benchmark for active reconstruction with six indoor scenes at four dynamic levels, one live clock, declared inputs, and no given scene bounds.
    \item We show that planning overhead can outweigh sophisticated view selection under fixed elapsed-time budgets.
    \item We introduce \method{}, an RGB-IMU-only reference system that plans while flying. It achieves competitive coverage and reconstruction quality without ground-truth poses, depth, or scene bounds.
\end{itemize}

%% file: sec/2_related_work.tex
\section{Related Work}
\label{sec:related}

\noindent\textbf{Active reconstruction} methods choose views that improve a scene model while a sensor moves.
FisherRF scores candidate views using Fisher information~\cite{jiang2024fisherrf}, and GAVIS models anisotropic visibility~\cite{xue2026gavis}.
Other methods tie view selection to an online Gaussian map.
ActiveGS combines reconstruction confidence with voxel exploration~\cite{jin2025activegs}, while ActiveGAMER uses rendering-based information gain in a coarse-to-fine scheme~\cite{chen2025activegamer}.
MAGICIAN and TRACE plan beyond the next view~\cite{li2026magician,zheng2026trace}.
R3CON scores candidates by renderability and avoids optimizing a radiance field online~\cite{jin2026r3recon}.
These methods improve view selection; ActiveBench evaluates how these gains translate to reconstruction when sensing, computation, and motion share one live clock.

\noindent\textbf{Scene prior} is typically provided to planners as a bounding box, following the convention in object reconstruction, where the object lies in a known bounded volume~\cite{scott2003viewplanning,isler2016infogain}.
Many active reconstruction methods need these bounds to initialize their exploration maps~\cite{feng2024naruto,chen2025activegamer,jin2025activegs,jin2026r3recon,li2026magician,zheng2026trace}.
Some papers state this input~\cite{jin2025activegs}; others leave its source unstated and set it in code or configuration~\cite{chen2025activegamer,jin2026r3recon,zheng2026trace}, where the box is taken from the ground-truth mesh or set per scene.
In contrast, frontier exploration~\cite{yamauchi1997frontier}, maps that grow on demand~\cite{hornung2013octomap}, and fixed canvases around the start~\cite{chaplot2020ans} do not need such a box.
Almost all of these works also assume a static scene.
DynActiveGS evaluates reconstruction in dynamic scenes with simulated pedestrians, but uses a ground robot and a step budget~\cite{duan2026dynactivegs}.
ActiveBench instead withholds the scene bounds from every method and lets people and objects move during the flight.

\noindent\textbf{Pose and depth inputs} are typically provided by the simulator, although some works estimate one of the two.
Jiang \etal track the camera online but rely on a depth sensor~\cite{jiang2025multimodal}, and ActMVS estimates depth from monocular images but uses given poses~\cite{pu2026actmvs}.
Meanwhile, recent advances enable both poses and depth to be estimated online.
Visual--inertial estimation has moved from sparse features~\cite{qin2018vinsmono,campos2021orbslam3} to dense bundle adjustment~\cite{teed2021droidslam} with inertial constraints and Gaussian mapping~\cite{wu2025vingsmono,zhu2026vigsslam}.
Learned reliability weights keep moving content out of tracking and mapping~\cite{zheng2025wildgsslam,li2026droidw}, and monocular models predict dense metric depth from a single image~\cite{wang2025moge2}.
\method{} integrates these capabilities with asynchronous exploration, allowing pose estimation, mapping, and view planning to operate while the agent moves.

\noindent\textbf{Time budgets.}%
Existing budgets count decisions as steps~\cite{chen2025activegamer,li2026magician,xue2026gavis} or combine computation with path-derived travel time~\cite{jin2025activegs,jin2026r3recon,zheng2026trace}, leaving turning costs and concurrent scene evolution incompletely represented. Such assumptions simplify evaluation but do not hold in deployment, and other fields have started to move away from this setting.
Streaming perception~\cite{li2020streaming} proposed the task of scoring video recognition methods on a live stream with the hardware in the loop, since ``by the time an algorithm finishes processing a particular frame, the surrounding world has changed''.
Live-game evaluation~\cite{pan2026worldwontwait} lets the world change while a model computes, and asynchronous navigation~\cite{dualvln2025,fsdvln2026,slowbrain2026} keeps the agent acting while slow reasoning runs; ActiveBench applies this principle to active 3D reconstruction.

%% file: sec/3_activebench.tex
\section{ActiveBench: Task and Evaluation Protocol}
\label{sec:activebench}

\begin{figure}[t]
\centering
\includegraphics[width=0.9\columnwidth]{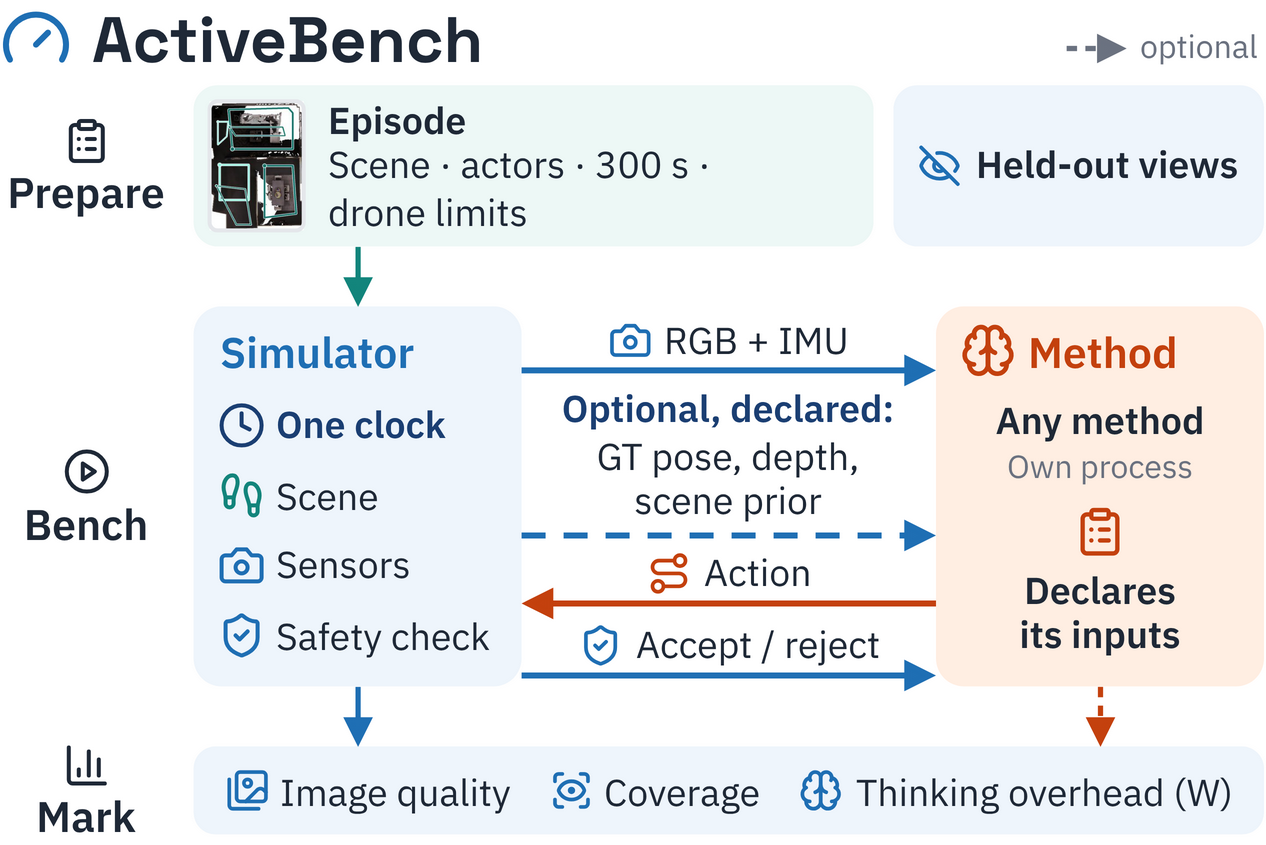}
\caption{\textbf{Overview of ActiveBench.}}
\vspace{-1em}
\label{fig:activebench_pipeline}
\end{figure}

ActiveBench relaxes all three assumptions of Sec.~\ref{sec:intro}.
Instead of a sequence of viewpoints, it scores a system that runs for a fixed time in an ever-changing world.
The benchmark is extendable, since a new scene needs only an asset with actor routes, and a new method needs one adapter that translates its inputs and outputs.
Figure~\ref{fig:activebench_pipeline} presents an overview of the design. The simulator builds on Habitat-Sim~\cite{savva2019habitat} and renders the 3DGS scenes with Habitat-GS~\cite{xia2026habitatgs}; ActiveBench adds the live clock, the distractors, the IMU, the safety check, and the input contract.%

\subsection{Task Definition}
\label{sec:benchmark_task}
Given only the inputs declared in its contract, a method must reconstruct the static scene $\mathcal{S}$ within an elapsed-time budget $T$ while the world, the sensors, and the drone keep running.
Formally, an episode consists of a persistent scene $\mathcal{S}$, the state of distractors $\mathcal{D}_{\ell}(t)$ that move through it at dynamic level $\ell$, a takeoff pose $q_0$, and a budget $T$.
The drone has a pose $q(t)=(x,y,z,\psi,\theta)$ of position, yaw, and pitch.
The $i$-th sensor measurement $o_i$ is captured at time $t_i$ and delivered to the method at its arrival time $a_i\geq t_i$ due to latency.
The input contract $\mathcal{C}$ specifies which inputs a method has access to. At time $t$, its available measurement history contains only permitted observations that have already arrived:
$\mathcal{H}_{\mathcal{C}}(t)=\{o_i : a_i\leq t,\ o_i \text{ permitted by } \mathcal{C}\}$.

From this history, the method computes a motion command $u$, which is a target pose or a timed trajectory.
If the computation takes $\delta$ seconds, the command is issued at $t+\delta$, when the drone is at $q(t+\delta)$ and the distractors are at $\mathcal{D}_{\ell}(t+\delta)$. It is executed only if the safety check admits it (Sec.~\ref{sec:execution_protocol}).
While no command executes, the drone hovers.
At $t=T$, the platform cuts off the flight and yields up to two reconstructions. One is reconstructed by a common 3DGS backend with recorded frames. The other is an optional native map from the method.
The goal is to reconstruct $\mathcal{S}$ alone, so both outputs are scored against views of the scene without distractors (Sec.~\ref{sec:benchmark_metrics}).

\subsection{Scenes and Scene Prior}
\label{sec:scene_knowledge}

\noindent\textbf{Scenes.}
\label{sec:dynamic_levels}
The suite contains six indoor scenes in two modalities (Fig.~\ref{fig:teaser}).
Three are meshes, namely \texttt{apartment\_1} and \texttt{skokloster-castle} from the Habitat assets and \texttt{17DRP5sb8fy} from Matterport3D~\cite{savva2019habitat,chang2017matterport3d}.
Meshes give exact geometry, but their appearance is baked and does not change with the viewpoint.
The other three are 3DGS scenes from InteriorGS~\cite{miao2026interiorgs,xia2026habitatgs}, namely \texttt{interior\_0007}, \texttt{interior\_0044}, and \texttt{interior\_0637}.
They render view-dependent appearance, including glossy floors and mirror walls, which challenges both pose estimation and reconstruction.
We chose the six scenes so that each factor that shapes a flight appears at both of its ends: they range in scale from a three-room apartment to a supermarket hall of about $21\times23$\,m, in height from a flat with a low ceiling to a hall of more than 7\,m, in layout from multi-room homes to open halls, and in texture from stocked shelves to plain walls.

\noindent\textbf{Dynamic levels.}
Each scene comes in four dynamic levels of increasing difficulty.
D0 is static, and each level from D1 to D3 adds distractors on authored routes on top of the previous one.
At D3, a scene holds three to six people and three to five rigid objects.
The objects prevent a method from removing distractors by semantic class alone: a method that masks a priori dynamic classes~\cite{bescos2018dynaslam} can mask a pedestrian, but not a box. To decouple motion from semantics, objects move not only on the floor but also through the air and along the walls. These unconventional routes are meant to be a stress test rather than a model of everyday scenes. Further evaluation of the activity can be found in the supplement.

\noindent\textbf{Scene prior.}
By default, ActiveBench withholds the scene box from every method. If a method requires a box to allocate its map, it receives a scene-agnostic box of $40\times40\times10$\,m around the takeoff pose, which we verified to enclose every scene of the suite. Only a method that cannot fly with this box gets the ground-truth box, and its results are marked with $\dagger$.

\subsection{Input Contract}
\label{sec:input_contract}

The contract $\mathcal{C}$ of a method lists everything it receives, and the platform delivers nothing else.
A method receives the RGB stream or one frame at the end of each of its actions, together with the camera intrinsics.
We derive the IMU from the motion that the drone executes rather than from the commands, and degrade it with white noise and a drifting bias to mimic a real sensor, and it reaches the method one sample period after it was measured.
Depth and camera poses are optional.
If a contract declares them, the platform attaches the ground-truth depth map and pose to every frame that the method receives.
A method without poses has no world frame.
It therefore commands the drone in the camera frame of a frame it has received, and the platform executes the command from the pose that the drone had at that frame.
The contract further states the scene prior of Sec.~\ref{sec:scene_knowledge} and every \emph{service}. A service is a type of simulator query, such as the rendered depth of a candidate view. The contract fixes which services are allowed, and the individual calls issued during the flight are logged.
A method keeps the sensing it was designed with, and its results carry this declaration as summarized in Table~\ref{tab:main_results}.

\subsection{Real-Time Execution}
\label{sec:execution_protocol}

Unlike a mission time derived from the path length, an episode runs on one monotonic wall clock, on which the scene, the sensors, and the drone advance while a method computes.
The delay $\delta$ of Sec.~\ref{sec:benchmark_task} is therefore the real computation time on the hardware at hand.
The platform requests decisions at 2\,Hz, and a method that answers while a command is running may keep it, replace it, or issue none.
All methods fly the same drone (Sec.~\ref{sec:exp_setup}).
Before a command starts, the platform sweeps the drone body, represented by a sphere, along the commanded trajectory.
We check this sweep against a voxel model of the static scene at 5\,cm, in which every voxel is labeled \textit{occupied}, \textit{free}, or \textit{unknown}, and against the boxes of the distractors at the times at which the drone would pass them.
\textit{Unknown} voxels are neither \textit{free} nor \textit{occupied}, such as the inside of walls and the space outside the scene, and they block a motion like occupied ones.
If the sweep leaves the free voxels or touches a distractor, the platform refuses the command, the drone hovers while the clock runs, and the method only learns that its command was refused.
In our experiments, the platform refuses 18 to 59\% of the commands of a method.

\subsection{Evaluation Metrics}
\label{sec:benchmark_metrics}

\noindent\textbf{Reconstruction quality.}
To disentangle the acquisition from the reconstruction pipeline of a method, we score two outputs separately.
The first is the \emph{quality of the acquisition}.
After the budget depletes, we deploy a common 3DGS~\cite{kerbl2023gaussiansplatting,ye2025gsplat} backend to reconstruct the recorded frames, with one fixed recipe, ground-truth poses, and depth for its initialization.
The second output is the \emph{native map} of the method as it stands at the deadline.
If a method refines its map after the deadline, we report the result as a third, separately labeled output.
We render all outputs at held-out views and compare them with PSNR, SSIM~\cite{wang2004ssim}, and LPIPS~\cite{zhang2018lpips}.

\noindent\textbf{Coverage.}
Coverage measures the share of the observable scene surface that the recorded frames see. It needs a reference of what a flight could have observed, and a 3DGS scene, unlike a mesh, has no explicit surface to measure it against. We therefore build the reference for mesh and 3DGS scenes alike as a set of 3D points $\mathcal{P}$ obtained from rendered depth, and count a point as covered once a recorded frame sees it.
To build $\mathcal{P}$, we place reference views $\mathcal{V}$ on a 1 m lattice of the positions that the drone body can reach, at two heights and with 16 viewing directions each. We back-project the clean, distractor-free depth of every view in $\mathcal{V}$ and downsample the points on a 4 cm voxel grid. A point enters $\mathcal{P}$ only if a view of $\mathcal{V}$ at another position confirms it. A view $v$ confirms a point $p$, written vis$(p,v)=1$, if $p$ projects into $v$ at a depth $z_v(p)$ between 0.2 and 6\,m, is seen at an incidence cosine above 0.1, and agrees with the depth of that view, $|D_v(p)-z_v(p)|\leq\max(\varepsilon_a,\,\varepsilon_r z_v(p))$. Here, $D_v(p)$ is the depth of $v$ at the projection of $p$, and $\varepsilon_a=3$\,cm and $\varepsilon_r=0.02$ are an absolute and a relative tolerance.
The coverage of a flight with recorded frames $j=1,\dots,J$ is the share of the reference that at least one frame observes,
\begin{equation}
    C=\frac{1}{|\mathcal{P}|}\sum_{p\in\mathcal{P}}\max_{j}\,\operatorname{vis}(p,j).
    \label{eq:coverage}
\end{equation}
The depth of a recorded frame includes the distractors, so the surface behind a distractor cannot be observed.
All references and held-out views were identical and fixed before any method flew.
Coverage is lower in 3DGS scenes, which are larger and whose rendered depth varies slightly with the viewpoint, so coverage is only comparable within a scene.

\noindent\textbf{Thinking overhead.}
On a live clock, a method loses time whenever the drone waits for it, so we need a measure of waiting that is comparable across planners.
Seconds per decision do not provide this, since decisions buy different amounts of motion: a planner that thinks 10\,s and then flies a 30\,s trajectory keeps the drone waiting less than one that thinks 1\,s for every 0.5\,s step.
We therefore measure how long a method keeps the drone waiting per second of motion, and assign each instant to one of four states:
\emph{move}, while a command of the method runs;
\emph{refused}, the time lost after a refused proposal;
\emph{platform}, the wait for the next request, charged to no method;
and \emph{method}, all other time, while the method owes an answer.
We define the thinking overhead $W$ as
\begin{equation}
    W=\frac{T_{\mathrm{method}}+T_{\mathrm{refused}}}{T_{\mathrm{move}}},
\end{equation}
where each time is summed over all flights of a method.
$W$ is dimensionless, and a method that never moves has $W=\infty$.
A refused proposal is charged to the method that proposed it, and thinking that overlaps motion costs nothing.

%% file: sec/4_raum.tex
\section{\method{}: An RGB-IMU Baseline}
\label{sec:method}

\begin{figure*}[t]
\centering
\includegraphics[width=\linewidth]{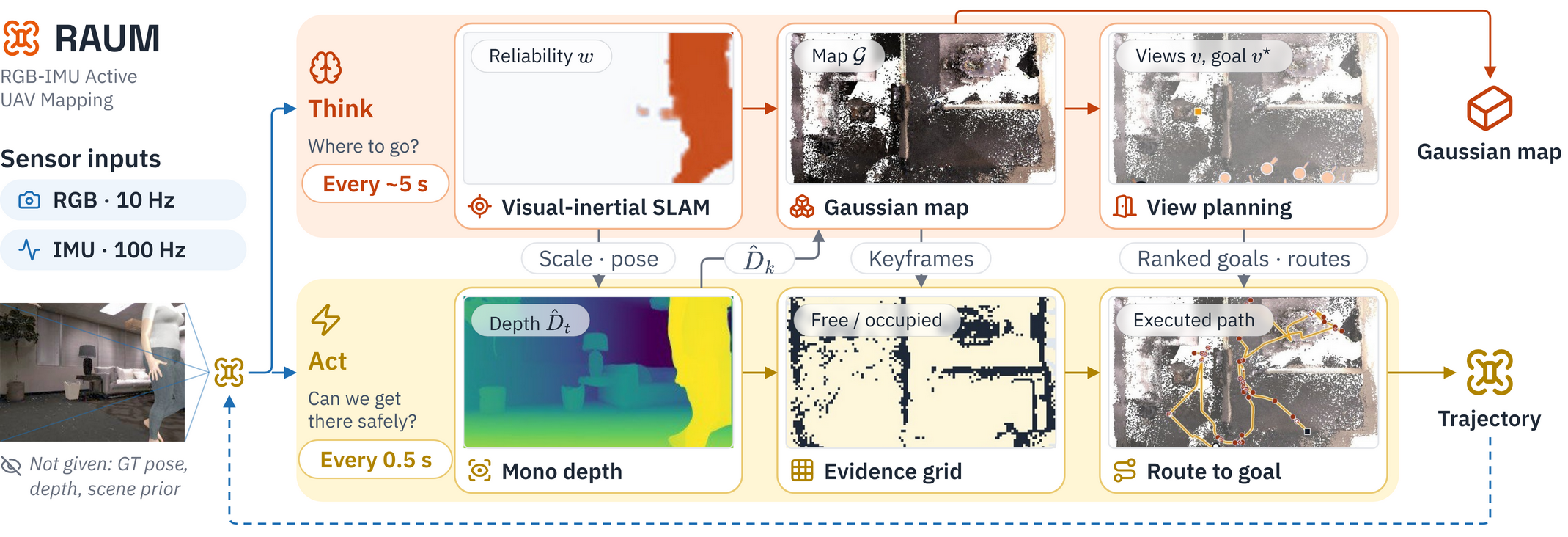}
\caption{\textbf{Overview of \method{}.}
From RGB and IMU alone, the Think loop (top) estimates keyframe poses with reliability $w$, builds a 3DGS map $\mathcal{G}$ from the metric depth $\hat{D}_k$ of each keyframe $k$, ranks view goals, and proposes a trajectory about every 5\,s. The Act loop (bottom) predicts the depth $\hat{D}_t$ of the latest frame, integrates it into a fast evidence grid, and checks the route to the best reachable goal every 0.5\,s.}
\vspace{-1em}
\label{fig:raum_pipeline}
\end{figure*}

\method{} (\textbf{R}GB-IMU \textbf{A}ctive \textbf{U}AV \textbf{M}apping)\footnote{\emph{\textbf{Raum}} is German for room and for space.} provides an RGB-IMU baseline for ActiveBench by integrating established estimation and mapping components with asynchronous planning. It is a slow-fast system~\cite{dualvln2025,fsdvln2026,slowbrain2026} with two loops (Fig.~\ref{fig:raum_pipeline}).
The \textit{Think loop} decides where to go, and the \textit{Act loop} checks that the drone can get there safely and refines the trajectory.

\subsection{Think Loop: View Planning}
\label{sec:method_think}

\noindent\textbf{Poses and map from RGB and IMU.}
\label{sec:method_perception}
\method{} estimates keyframe poses and per-pixel depths by dense bundle adjustment over learned correspondences~\cite{teed2021droidslam}.
Pre-integrated inertial measurements~\cite{forster2017preintegration} tie consecutive keyframes together and make the metric scale and gravity observable~\cite{qin2018vinsmono,zhu2026vigsslam}.
Moving distractors violate the static assumption behind bundle adjustment and would bias the poses.
The loop therefore multiplies the confidence of each reprojection residual by a learned per-pixel reliability~\cite{zheng2025wildgsslam,li2026droidw}; following DROID-W~\cite{li2026droidw}, $w\in[0,1]$ is derived from the consistency of image features across views and is close to 1 where they agree and close to 0 where they do not.
The reliability is re-estimated in alternation with the state.
For mapping, the loop predicts dense depth for every keyframe with a monocular geometry model~\cite{wang2025moge2} and scales it to the estimate, which gives $\hat{D}_k$.
It seeds a Gaussian map~\cite{kerbl2023gaussiansplatting} $\mathcal{G}$ from $\hat{D}_k$ wherever $w$ is high and weights its photometric loss by $w$, so that a distractor crossing the view neither seeds geometry nor pulls on the map.
The map is optimized online and serves two purposes.
It is the native reconstruction of the system, which we score as it stands at the deadline, and it is the scene model that the planner reads.
Each flight opens with a short vertical motion and a full turn to initialize the metric scale, so planning starts about 25\,s into the 300\,s budget.

\noindent\textbf{Exploration target.}
Planners that receive a scene box explore the unknown voxels within. Without one, \method{} instead infers exploration bounds from collected observations.
From each map revision, \method{} derives a voxel model in which a voxel is \emph{occupied} if it contains opaque Gaussians; \emph{free} if a keyframe ray has passed through it; and \emph{unknown} otherwise.
Most \emph{unknown} voxels lie behind walls or above the ceiling and can never be observed.
In the spirit of frontier exploration~\cite{yamauchi1997frontier}, \method{} defines the \emph{explore set} $\mathcal{E}$ from what has been observed.
It holds two kinds of voxels: the frontier, i.e.\ unknown voxels next to observed free space between the estimated floor and ceiling, and surfaces that the map holds but no keyframe has measured yet.
The floor and the ceiling are estimated from the map, as the 10th and the 90th percentile of the heights of the occupied voxels below and above the camera.
The explore set moves outward as the drone sees more and vanishes where the observed free space is enclosed by surfaces.

\noindent\textbf{View goals.}
About every 5\,s, a goal job spreads twelve candidate positions over the observed free space by farthest-point sampling.
It scores a candidate $v$ with $U(v)=\lambda\,N_{\mathcal{E}}(v)+\sum_{p\in\mathcal{M}(v)}(1-R_p(v))$.
Here, $N_{\mathcal{E}}(v)$ counts the explore-set voxels visible from $v$, $\mathcal{M}(v)$ are the map points visible from $v$, and $R_p(v)\in[0,1]$ is the renderability of R3CON~\cite{jin2026r3recon}, which is high when the views collected so far already support rendering $p$ from $v$. The weight $\lambda=1000$ lets exploration dominate, so the second term mainly orders candidates that reveal similar amounts.
To avoid leaving a room half finished, a weight $m(v)$ prefers the candidates in the room that the drone is currently exploring.
Finally, on a live clock a view is worth what it gains per unit of time, so the job ranks the candidates by $s(v)=\bigl(m(v)\,U(v)+\lambda\,N_{\mathrm{path}}(\pi_v)\bigr)/\bigl(1+T_{\mathrm{fly}}(\pi_v)\bigr)$ and selects $v^{\star}=\arg\max_{v}s(v)$, where $\pi_v$ is the route to $v$, $T_{\mathrm{fly}}(\pi_v)$ its flight time under the motion limits, and $N_{\mathrm{path}}$ the number of explore-set voxels seen on the way.

\subsection{Act Loop: Motion Planning}
\label{sec:method_act}

Between two goal jobs, the pose estimate changes and distractors cross the scene, so the Act loop adjusts the motion on the freshest evidence.

\noindent\textbf{Evidence grid.}
The Gaussian map represents the static scene and cannot tell the drone what currently stands in its way, so the Act loop keeps a second, short-term map.
The same monocular depth model also runs on the image stream, and the loop scales its output with a factor $\kappa$ fitted to the estimated depth, $\hat{D}_t=\kappa\,D^{\mathrm{mono}}_t$, and integrates it with the estimated pose into an occupancy grid, as in probabilistic occupancy mapping~\cite{hornung2013octomap}. A log-odds grid accumulates evidence, so even with clamping~\cite{hornung2013octomap} a cell that an obstacle has left needs several free observations before it reads free.
In the grid of \method{}, every cell $c$ stores the time $t^{\mathrm{hit}}_c$ of its latest surface hit and the time $t^{\mathrm{free}}_c$ of its latest free observation.
A cell is occupied if $t^{\mathrm{hit}}_c>t^{\mathrm{free}}_c$ and at least two frames have hit it.
For example, a person who stops in a doorway is marked occupied once two frames have hit them there; when a later frame sees through the doorway, its free observation is newer, and the cells become free again.
Static structure is hit by every frame that sees it and stays occupied.
With every goal job, the grid is rebuilt from scratch in less than a second, so that pose corrections do not leave misplaced obstacles behind. All keyframes are integrated again with their refined poses and depths, followed by the most recent stream frames.
Between two rebuilds, the stream frames update the grid incrementally.

\noindent\textbf{Admission and monitoring.}
At each decision, the loop predicts the current pose from the latest estimate and the IMU and goes through the ranked goals in order.
It searches a route $\pi$ to a goal through the free voxels of the latest map revision, restricted to voxels at which the drone body is clear of every occupied cell of the grid, and with a cost that favors clearance over the shortest path.
It admits the first goal whose timed route passes the same body check.
The loop does not commit to the whole route.
It issues the next six seconds of it as a timed trajectory that ends at rest, and it admits the following piece 2.5\,s before the running one ends, so the drone moves through the handover without stopping and still has a way to stop safely if no new piece is admitted. Both horizons are fixed design choices.
Since \method{} has no world frame, the trajectory is expressed in the camera frame of the frame it was planned from, as the contract requires (Sec.~\ref{sec:input_contract}).
At decisions that admit nothing new, the loop re-checks the running trajectory against the current grid and brakes if a cell on it has become occupied.

\noindent\textbf{Motion continuity.}
Monocular depth is noisy and can mark free cells near the drone as occupied. Such phantom obstacles would make every route fail the admission check and leave the drone hovering, so three rules keep it moving.
\emph{Leaving.} If the drone rests closer to an occupied cell than its clearance, every motion fails the check at its first sample.
Such a motion is admitted if its distance to the occupied cells never falls below the value at its start and if it reaches the full clearance within 0.5\,m.
\emph{Release.} The loop keeps an admitted goal until the drone arrives.
If the route to this goal fails the loop's own check and the goal lies in the room that the drone is in, the goal is released at once and the next feasible goal is flown, whereas a goal in another room is kept for 10\,s.
\emph{Set aside.} If a command of the system ends without having started and the pose estimate shows that the drone has not arrived, its goal is set aside and not issued again.
Pose corrections need no rule, since every decision re-plans the route from the current pose estimate.
All conditions use only the system's own estimates and the lifecycle of its own commands, and \method{} never reads why a command did not start, since this would hint at ground-truth geometry.

%% file: sec/5_experiments.tex
\section{Experiments}
\label{sec:experiments}

\subsection{Experimental Setup}
\label{sec:exp_setup}

In the main experiment, we conducted 648 flights of $T=300$\,s with nine methods, namely \method{}, a random walk, and seven prior methods, namely ActiveGS~\cite{jin2025activegs}, R3CON~\cite{jin2026r3recon}, TRACE~\cite{zheng2026trace}, ActiveGAMER~\cite{chen2025activegamer}, MAGICIAN~\cite{li2026magician}, and the view-selection criteria FisherRF~\cite{jiang2024fisherrf} and GAVIS~\cite{xue2026gavis}. All methods are tested on all six scenes at four dynamic levels, three times each.
They fly the same drone, modeled after a Holybro QAV250 with a Siyi A8 mini mounted in nose mode, which moves at up to 0.5\,m/s and $60^\circ$/s and has a body radius of 0.15\,m.
Its camera produces RGB at 10\,Hz and $640\times480$ with a $75^\circ$ horizontal field of view, and its IMU samples at 100\,Hz.
All flights run on a system with an AMD Ryzen~9~9950X and an NVIDIA RTX~5090 with 32\,GB of system RAM.
Each existing method runs its latest released code behind one adapter, with its algorithm unchanged and the sensing it was designed with.
Table~\ref{tab:main_results} marks the inputs of every method.

\subsection{Main Results}
\label{sec:exp_main}

\input{tables/main_results}

\begin{figure*}[t]
\centering
\includegraphics[width=\textwidth]{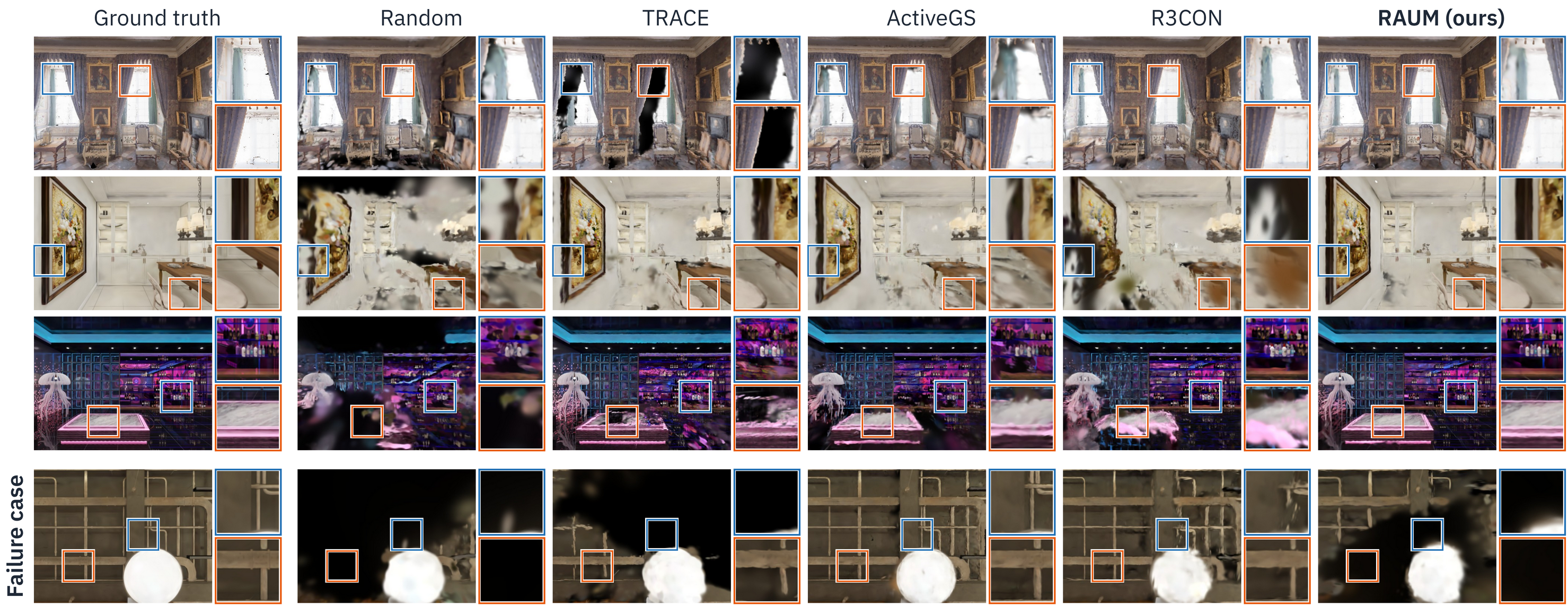}
\caption{\textbf{Qualitative comparison with the common backend.}
We render held-out views at D3 from the common backend, trained on the images that each method collected, in \texttt{skokloster-castle}, \texttt{interior\_0637}, \texttt{interior\_0007}, and \texttt{interior\_0044}.
Black regions were never observed.
The last row is a failure case, caused by \method{} rarely looking upwards in a tall hall.}
\vspace{-1em}
\label{fig:qual_common}
\end{figure*}

\begin{figure}[t]
\centering
\includegraphics[width=0.95\columnwidth]{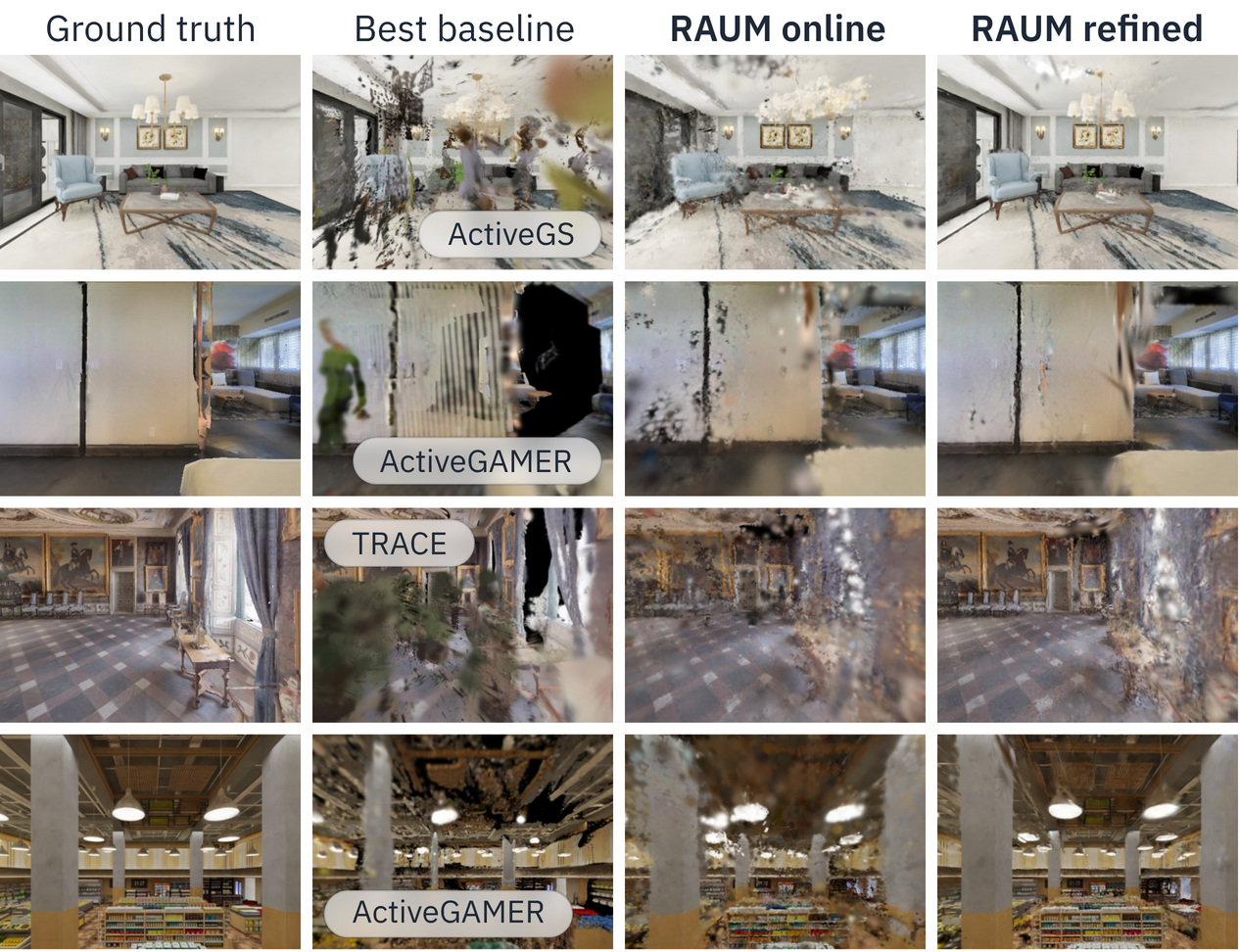}
\caption{\textbf{Sample views of native maps.}
We render held-out views at D3 from the native maps.
Unlike \method{}, the best baseline map on each view is built with ground-truth poses and depth.}
\vspace{-0.5em}
\label{fig:qual_own}
\end{figure}

Table~\ref{tab:main_results} compares all methods under the standard protocol.
\method{} is the only method that receives neither poses nor depth. Per-scene and per-level results are in the supplement.

\noindent\textbf{Acquisition quality.}
\method{} collects the images that reconstruct best: with the common backend it leads on PSNR, SSIM, and LPIPS, by 1.1\,dB over ActiveGS and 1.3\,dB over R3CON (Table~\ref{tab:main_results}, examples in Fig.~\ref{fig:qual_common}).
This advantage is consistent with greater viewpoint diversity during motion, since \method{} is in motion almost two minutes longer per flight than either of them.
The lead is largest on the views of regions that distractors pass through: averaged over D1 to D3, \method{} reaches 22.43\,dB, ActiveGS 21.13\,dB, and R3CON 19.54\,dB.

\noindent\textbf{Coverage.}
\method{} reaches a coverage comparable to the strongest planners.
\method{} and R3CON observe the most surface and lie within 0.4 points of each other, 7 points ahead of ActiveGS.
\method{} leads in the three mesh scenes (88.5\% in the apartment, 71.2\% in the Matterport flat, 89.9\% in the castle) and at the static level D0, by 8.6 points (see supplement).
In the supermarket hall, 43\% of the reference surface lies more than 4\,m above the floor. Below this height \method{} observes as much as R3CON, and the gap comes from above: R3CON tilts its camera upward by more than $20^\circ$ in half of its frames, \method{} in 14\%, and it observes 29.1\% compared to 40.6\% in total (Fig.~\ref{fig:qual_common}).
With distractors, the safety check refuses almost four times as many of its proposals, its path shortens from 65.4 to 56.4\,m, and its coverage falls from 62.5\% at D0 to 57.0\% at D3.
Its coverage is thus limited by where it looks and by the motion that distractors take away, and not by its sensing (Sec.~\ref{sec:exp_ablation}).

\noindent\textbf{Native map.}
At the deadline, the native map of \method{} is level with that of ActiveGS, which is built from ground-truth poses and depth, and 1.5 to 5.3\,dB above those of the other four methods that keep one.
About half a minute of refinement after the deadline raises it further to 17.84\,dB, which lies outside the 300\,s budget and is not ranked.
The native map of \method{} is the least affected by dynamic distractors. In the first three rows of Fig.~\ref{fig:qual_own}, the best baseline map retains people or objects that crossed the view.
On the views that distractors pass through, \method{}'s native map scores 16.89\,dB at the deadline (18.93\,dB after refinement), compared to 16.75\,dB for ActiveGS and at most 15.2\,dB for the other methods.
Exact poses and depth alone thus do not keep distractors out of a map.

\subsection{Analysis}
\label{sec:exp_clock}
\begin{figure}[t]
\centering
\includegraphics[width=0.9\columnwidth]{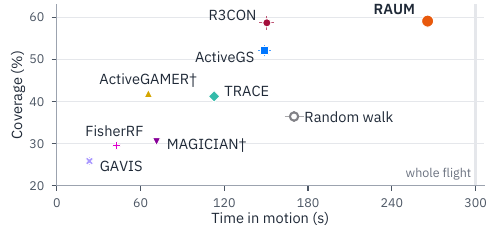}
\caption{\textbf{Time in motion against coverage.}
Each point is one method, averaged over all flights, and the bars show the standard deviation of the repeat means.
The ring marks the random walk, and $\dagger$ indicates methods that use the scene box.}
\vspace{-1em}
\label{fig:motion_coverage}
\end{figure}
\noindent\textbf{Time in motion.}
Over the eight methods with a planner, a method that can keep the drone in motion for longer tends to observe more and reach a higher PSNR (Fig.~\ref{fig:motion_coverage}).
The Spearman rank correlation of time in motion is 0.93 with coverage and 0.95 with PSNR, where 1 would mean the same order.
The relation also holds within a method: in the same scene, a flight that flies one meter farther observes 0.60 more points of coverage.
The thinking overhead $W$ shows where the time goes: \method{} waits only 0.12\,s for every second it moves, because its planning overlaps its flight.
FisherRF and GAVIS invest 12 and 22\,s in a decision, which suits the budget of views they were designed for but allows only 20 and 12 decisions per flight.
As a result, three of the seven prior methods observe less surface than the random walk.
The gap between the method that moves most and the one that moves least is 33 points of coverage, whereas the three best methods lie within 7.0 points.
How long a method lets the drone move therefore matters as much as view scoring.

\begin{figure}[t]
\centering
\includegraphics[width=0.9\columnwidth]{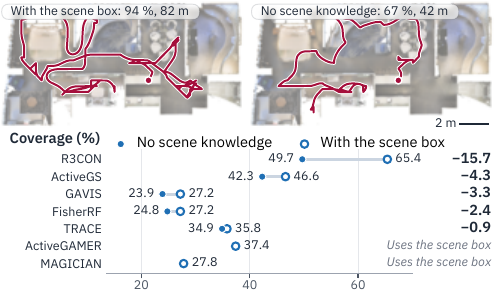}
\caption{\textbf{Effect of the scene box.}
\emph{Top:} two flights of R3CON in \texttt{17DRP5sb8fy} at D0 with (left) and without (right) the scene box.
\emph{Bottom:} coverage of every box-using method with (hollow) and without (filled) the scene box.}
\vspace{-2em}
\label{fig:scene_prior}
\end{figure}

\noindent\textbf{Scene prior.}
\label{sec:exp_scene_prior}
Most existing planners require the scene box, and for some it matters substantially (Fig.~\ref{fig:scene_prior}), so we treat it like poses and depth, as an input that has to be declared.
On the four scenes where we flew both settings, R3CON on average loses 15.7 points of coverage and 3.1\,dB without the box.
This is due to its exploration term's preference for unknown voxels.
In a tight box, these voxels are rooms that it has not visited yet, whereas in a box larger than the building they are mostly space overhead and outside.
For the other four methods the differences are smaller and not consistent across scenes, and ActiveGAMER and MAGICIAN are built around the box, so we run them with it throughout.

\noindent\textbf{Dynamic distractors.}
\label{sec:exp_dynamics}
ActiveBench does not end a flight when a method fails to avoid a collision, since a flight that is cut short says little about reconstruction.
Instead, the safety check refuses the motion, and the failure is charged as lost time.
As a result, all contacts in the campaign occur while a drone stands still and a distractor moves into it.
At D3, between 8 and 30\% of the checked motions of every method are refused because of a moving person or object.
We find no method that reliably steers its proposals away from distractors. All planners, \method{} included, choose routes on a map of what they have already seen, whereas the safety check tests each route against where people and objects will be when the drone passes them.

\subsection{Ablation Study}
\label{sec:exp_ablation}
\noindent\textbf{RGB-IMU sensing.}
To separate estimation from planning, we fly \method{} with ground-truth poses and depth on all scenes at D0 and D3 with three repeats.
Its native map gains 2.9\,dB on average and improves in nearly all runs.
It then reaches 18.8\,dB at the deadline, which is 2.6\,dB above the best baseline map on the same scenes and levels.
Coverage, however, changes by only 1.2 points, within the spread of the repeats.
Estimating poses and depth thus costs fidelity of the native map and nothing of the acquisition.

\noindent\textbf{Motion continuity.}
The two loops alone do not keep the drone moving.
Without the three rules of Sec.~\ref{sec:method_act}, \method{} reaches 53.0\% coverage and 19.42\,dB at $W=0.34$ (all scenes at D0 and D3, three repeats).
The rules cut the overhead to $W=0.13$ and add 6.8 points of coverage and 1.9\,dB, mostly by keeping flights from stalling: without them, 7 of 36 flights fly only 10 to 30\,m.
The supplement ablates the components of the view planner and the reliability weights.

\noindent\textbf{Limitations.}
\label{sec:limitations}
ActiveBench is a simulation benchmark, and its people and objects follow authored routes.
It is hardware-bounded, so a result belongs to the computer on which it was measured.
\method{} trails R3CON in coverage in the three 3DGS scenes, most clearly in a tall hall, where it rarely looks up at the high surfaces.
\method{}'s reliability weights measure feature consistency and do not identify distractors explicitly, and it does not yet anticipate the motion of people and objects or deliberately return to the surfaces they hid.
Its own map stays below the common backend on the same images, largely because of pose error.
A promising direction is a planner that predicts where distractors will be and revisits what they occluded.

%% file: tables/main_results.tex
\begin{table*}[t]
\centering
\footnotesize
\setlength{\tabcolsep}{3.5pt}
\caption{\textbf{Main results} on six scenes and four dynamic levels with 300\,s flights and three repeats.
We report the mean $\pm$ standard deviation, with the best result in bold and the second best underlined.
\emph{Native} is the method's own map at the deadline, where -- indicates no renderable map and $^{\ast}$ the map after refinement past the deadline.
\partly{} marks a scene-agnostic box and $\dagger$ the ground-truth box (Sec.~\ref{sec:scene_knowledge}).
$W$ is the thinking overhead and \emph{Moving} the seconds per flight with a trajectory executing.}
\begin{tabular}{l>{\columncolor{gtpose}\centering\arraybackslash}p{0.9cm}>{\columncolor{gtdepth}\centering\arraybackslash}p{0.9cm}>{\columncolor{gtbox}\centering\arraybackslash}p{0.9cm}cccccccc}
\toprule
Method & \multicolumn{3}{c}{{\setlength{\fboxsep}{1.5pt}GT [\colorbox{gtpose}{\strut pose}\,\colorbox{gtdepth}{\strut depth}\,\colorbox{gtbox}{\strut box}]-free}} & PSNR $\uparrow$ & SSIM $\uparrow$ & LPIPS $\downarrow$ & Coverage (\%) $\uparrow$ & Native PSNR $\uparrow$ & $W$ $\downarrow$ & Moving (s) $\uparrow$ \\
\midrule
Random walk & -- & -- & \yes & 14.34 $\pm$ 0.17 & 0.474 & 0.610 & 36.4 $\pm$ 1.2 & -- & \underline{0.62} & \underline{170} \\
FisherRF~\cite{jiang2024fisherrf} & -- & -- & \partly & 14.65 $\pm$ 0.22 & 0.487 & 0.556 & 29.5 $\pm$ 1.0 & 13.59 & 5.90 & 43 \\
ActiveGS~\cite{jin2025activegs} & -- & -- & \partly & \underline{20.02} $\pm$ 0.03 & 0.663 & \underline{0.412} & 52.1 $\pm$ 1.4 & \textbf{15.96} & 0.85 & 149 \\
ActiveGAMER$^{\dagger}$~\cite{chen2025activegamer} & -- & -- & -- & 17.09 $\pm$ 0.19 & 0.590 & 0.476 & 41.9 $\pm$ 0.8 & 13.96 & 2.83 & 66 \\
MAGICIAN$^{\dagger}$~\cite{li2026magician} & -- & -- & -- & 14.70 $\pm$ 0.03 & 0.469 & 0.528 & 30.4 $\pm$ 0.3 & -- & 3.10 & 72 \\
GAVIS~\cite{xue2026gavis} & -- & -- & \partly & 13.55 $\pm$ 0.25 & 0.445 & 0.610 & 25.8 $\pm$ 0.9 & 10.64 & 11.72 & 23 \\
TRACE~\cite{zheng2026trace} & -- & -- & \partly & 17.55 $\pm$ 0.14 & 0.578 & 0.480 & 41.2 $\pm$ 1.3 & 14.43 & 1.55 & 113 \\
R3CON~\cite{jin2026r3recon} & -- & -- & \partly & 19.83 $\pm$ 0.29 & \underline{0.671} & 0.419 & \underline{58.7} $\pm$ 1.7 & -- & 0.89 & 151 \\
\midrule
\method{} & \yes & \yes & \yes & \textbf{21.09} $\pm$ 0.16 & \textbf{0.709} & \textbf{0.368} & \textbf{59.1} $\pm$ 1.5 & \textbf{15.96} (17.84$^{\ast}$) & \textbf{0.12} & \textbf{266} \\
\bottomrule
\end{tabular}
\vspace{-0.5em}
\label{tab:main_results}
\end{table*}

%% file: sec/6_conclusion.tex
\section{Conclusion}
\label{sec:conclusion}

We presented ActiveBench, a benchmark that evaluates active reconstruction without three common assumptions, namely a static world of known extent, given poses and depth, and free turning and thinking.
We also presented \method{}, which demonstrates competitive reconstruction and coverage from RGB-IMU inputs while substantially reducing the thinking overhead.
Our results show that planning overhead can outweigh the benefits of sophisticated view selection.
We will release the benchmark, all adapters, and \method{}, and we firmly believe that ActiveBench shifts the goal from selecting informative views to acquiring them in a world that does not wait, toward autonomous reconstruction of unknown, changing environments.

%% file: sec/X_suppl.tex
\clearpage
\maketitlesupplementary
\appendix
\setcounter{table}{0}\renewcommand{\thetable}{S\arabic{table}}\renewcommand{\theHtable}{S\arabic{table}}
\setcounter{figure}{0}\renewcommand{\thefigure}{S\arabic{figure}}\renewcommand{\theHfigure}{S\arabic{figure}}
\setcounter{equation}{0}\renewcommand{\theequation}{S\arabic{equation}}\renewcommand{\theHequation}{S\arabic{equation}}
\setcounter{dbltopnumber}{3}\setcounter{topnumber}{3}\setcounter{totalnumber}{5}
\renewcommand{\dbltopfraction}{0.9}\renewcommand{\topfraction}{0.9}\renewcommand{\textfraction}{0.08}
\renewcommand{\dblfloatpagefraction}{0.8}\renewcommand{\floatpagefraction}{0.8}

This supplement is organized around three questions.
Is the clock real and the comparison fair (Sec.~\ref{supp:sec:activebench})?
How is the flight time spent, and how does this show in the results (Secs.~\ref{supp:sec:time} to~\ref{supp:sec:dynamics})?
And what inside \method{} matters (Secs.~\ref{supp:sec:method} and~\ref{supp:sec:inside})?
Three results stand out.
\method{} moves for 266 of the 300\,s of a flight because its computing overlaps its motion, and to first order no baseline reaches this at any speed of computation (Figs.~\ref{supp:fig:time_split} and~\ref{supp:fig:whatif}).
The clock is real for every method (Table~\ref{supp:tab:fidelity}).
Without given poses, the native map of \method{} holds no more geometry where distractors moved than in comparable free space beside it (Table~\ref{supp:tab:ghosts}, Fig.~\ref{supp:fig:native_maps}).
Section~\ref{supp:sec:qual} adds qualitative results.

\section{ActiveBench Details}
\label{supp:sec:activebench}

This section documents the implementation details of the benchmark.

\subsection{Live Clock and Execution}
\label{supp:sec:execution_protocol}

Table~\ref{supp:tab:protocol} lists the protocol at a glance, and the text gives the reasons behind two of its choices.

\begin{table*}[t]
\centering
\footnotesize
\setlength{\tabcolsep}{5pt}
\begin{tabular}{@{}lp{0.80\textwidth}@{}}
\toprule
Clock & One monotonic wall clock, budget $T=300$\,s. Thinking, turning in place, and flying are charged alike, one second per second. The simulator runs its control loop at 100\,Hz whatever the method does. \\
Decisions & The platform offers every method the same 2\,Hz decision slots, and a method is asked again only after it has answered. A \emph{blocking} method, which answers one action at a time, is asked once per completed action; a method that plans while it moves is also asked while a command runs. \\
RGB & 10\,Hz, $640\times480$, horizontal field of view $75^\circ$. \\
IMU & 100\,Hz, derived from the executed motion, including the time at rest. White noise of 0.002\,m/s$^2$/$\sqrt{\mathrm{Hz}}$ and $2\times10^{-4}$\,rad/s/$\sqrt{\mathrm{Hz}}$, bias random walks of $4\times10^{-4}$\,m/s$^3$/$\sqrt{\mathrm{Hz}}$ and $10^{-5}$\,rad/s$^2$/$\sqrt{\mathrm{Hz}}$. A sample is delivered one sample period after it was measured, and a method that declares the IMU receives this noise model as its calibration. \\
Depth, poses & Simulator values for the frames a method receives, only if its contract declares them. \\
Drone & Translation up to 0.5\,m/s, yaw and pitch up to $60^\circ$/s, pitch within $[-90^\circ,+25^\circ]$. The body is a sphere of radius 0.15\,m with a contact margin of 0.005\,m. \\
Commands & A target pose or a trajectory of waypoints, optionally with arrival times. A method with poses commands in the world frame, a method without them in the camera frame of the frame it planned from. A leg that is faster than the limits allow is slowed to them. Without a command the drone hovers. \\
Safety check & Before a command starts, the body is swept along the whole motion against the 5\,cm voxel model of the static scene (occupied, free, unknown) and against the boxes of the distractors at the times at which the body passes them, each widened to cover a start up to 0.25\,s later than requested. A motion that fails is refused as a whole. An admitted motion is swept again while it executes. \\
\bottomrule
\end{tabular}
\caption{Protocol at a glance. All methods fly under these settings.}
\label{supp:tab:protocol}
\end{table*}

\paragraph{Process separation.}
The simulator and the method are separate processes with separate software environments, connected by ROS~2 messages~\cite{macenski2022ros2}.
The simulator owns the scene, the distractors, the sensors, the drone, and the clock, and the method owns its estimator, its map, and its planner.
A method therefore cannot stop the scene while it thinks, and its computation does not slow the clock.

\paragraph{Whole-motion refusal.}
The safety check exists so that no flight ends inside an obstacle or pushes through a person or an object; it is not an avoidance test.
A motion is refused before it starts, so the drone never comes to rest in contact, where every later command would fail at its first sample.
A method learns only that its command was refused, and never the obstacle class, the contact point, or any geometry.

\subsection{Clock Fidelity}
\label{supp:sec:environment}

Charging a method its real computation time requires that the simulator itself keeps real time, so we measure this on every flight of the comparison.

\begin{table}[t]
\centering
\footnotesize
\setlength{\tabcolsep}{5pt}
\begin{tabular}{@{}lccc@{}}
\toprule
 & Valid & Missed & Frame lateness (ms) \\
Method & flights & ticks & median / 99th pct. \\
\midrule
Random walk & 72 & 0 & 45 / 61 \\
FisherRF & 72 & 0 & 46 / 97 \\
ActiveGS & 72 & 0 & 43 / 72 \\
ActiveGAMER$^{\dagger}$ & 72 & 18 & 44 / 192 \\
MAGICIAN$^{\dagger}$ & 72 & 0 & 45 / 86 \\
GAVIS & 66 & 15 & 48 / 169 \\
TRACE & 72 & 0 & 45 / 161 \\
R3CON & 72 & 3 & 42 / 73 \\
\midrule
\method{} & 72 & 2 & 47 / 164 \\
\bottomrule
\end{tabular}
\caption{Flights and clock fidelity per method. \emph{Valid flights} are out of 72. \emph{Missed ticks} counts the frames of the 10\,Hz sensor schedule that the simulator skipped, over the valid flights of a method with 3{,}000 ticks each. \emph{Lateness} is the time from the exposure of a frame until the simulator hands it over. $\dagger$ indicates methods that use the scene box.}
\label{supp:tab:fidelity}
\end{table}

The simulator renders one frame at every tick of its 10\,Hz sensor schedule.
The simulator and the method share the GPU and the CPU of a flight, so a frame takes longer to render while the method computes.
When the simulator falls a full period behind its schedule, it skips that tick: the method gets one fewer image, and the scene and the clock run on.
Such missed ticks are rare: 38 of the 1.9 million ticks of all flights, and at most 0.6\% of the ticks of a single flight (Table~\ref{supp:tab:fidelity}).
A frame is handed over 42 to 48\,ms after its exposure in the median, and 99\% of the frames within 0.2\,s, for every method.
The clock that the methods are charged against is thus the real one, and it is the same for all of them.

\paragraph{Hardware and software.}
Every flight has one NVIDIA GeForce RTX~5090 to itself and runs on an AMD Ryzen~9~9950X or an equivalent CPU.
The simulator is based on Habitat-Sim~0.3.3~\cite{savva2019habitat}, with Habitat-GS~\cite{xia2026habitatgs} for the 3DGS scenes, under Ubuntu~24.04 with Python~3.12; \method{} runs on PyTorch~2.8 with CUDA~12.8, and each existing method runs in the software environment of its released code.
Section~\ref{supp:sec:whatif} estimates how the time in motion depends on the speed of computation.

\begin{table}[!t]
\centering
\footnotesize
\setlength{\tabcolsep}{4pt}
\begin{tabular*}{\columnwidth}{@{}p{0.21\columnwidth}@{\extracolsep{\fill}}p{0.75\columnwidth}@{}}
\toprule
Check & Requirement \\
\midrule
Core speed & A Python loop of $2\times10^{7}$ iterations on one core takes at most 1.5 times the 1.02\,s measured for this paper. \\
Clock & At most 1\% of the sensor ticks of a flight are missed, and 99\% of the frames of a method are handed over within 0.25\,s; this paper stays within 0.6\% and 0.19\,s. \\
Reference methods & FisherRF and R3CON, 24 flights each: their time in motion, coverage, and PSNR lie within two standard deviations of the values below. \\
\end{tabular*}
\begin{tabular*}{\columnwidth}{@{}l@{\extracolsep{\fill}}ccc@{}}
\midrule
 & Motion (s) & Coverage (\%) & PSNR (dB) \\
\midrule
FisherRF & $42.8\pm1.7$ & $29.5\pm1.0$ & $14.65\pm0.22$ \\
R3CON & $150.5\pm5.3$ & $58.7\pm1.7$ & $19.83\pm0.29$ \\
\bottomrule
\end{tabular*}
\caption{Checks of a run that joins a tier, with the values of this paper. The reference values are the mean and the standard deviation of the three repeats, with the PSNR of the common backend.}
\label{supp:tab:tier}
\end{table}

\paragraph{Community-driven extension.}
On a live clock, the speed of a method depends on its hardware, as it would in deployment.
ActiveBench is therefore designed as a living, extendable benchmark: with its public release, an online platform will gather re-runs of the benchmark by the community, including new methods, on different hardware, organized into tiers by GPU model and CPU class and ranked within a tier.
A run joins a tier by measurement, in three checks (Table~\ref{supp:tab:tier}).
Two concern the machine and the clock, and the third re-flies two reference methods, FisherRF and R3CON, on all six scenes and four levels.
Among the existing methods that completed every flight, these two depend most and least on the speed of computation, for 84\% and 34\% of a flight (Sec.~\ref{supp:sec:whatif}).
FisherRF exposes a machine of a different speed: by that estimate, computing 10\% slower shortens its time in motion by about 3.5\,s, which is two of its standard deviations, the tolerance of the check.
R3CON reacts least to the speed of computation, so a deviation in its results points to the setup of the benchmark rather than to the speed of the machine.
Every entry is listed with its time split (Sec.~\ref{supp:sec:time_split}), which shows how much of its result depends on the speed of computation, and with its flight records, from which the scores can be recomputed.

\subsection{Scenes and Dynamic Levels}
\label{supp:sec:scenes}

This section describes the scenes and the dynamic levels as they are configured, and Sec.~\ref{supp:sec:dynamics} shows what the levels do to a flight.

\begin{table}[!t]
\centering
\footnotesize
\setlength{\tabcolsep}{1.5pt}
\begin{tabular}{@{}llrrrrr@{}}
\toprule
 & & Area & Ceil. & Vol. & Ref. & Above \\
Scene & Layout & (m$^2$) & (m) & (m$^3$) & points & 4\,m (\%) \\
\midrule
\texttt{apartment\_1} & 3 rooms & 65 & 2.6 & 129 & 0.23\,M & 0 \\
\texttt{17DRP5sb8fy} & flat & 89 & 2.4 & 148 & 0.32\,M & 0 \\
\texttt{skokloster-castle} & hall & 100 & 3.9 & 307 & 0.39\,M & 3 \\
\texttt{interior\_0637} & 4 rooms & 129 & 2.7 & 255 & 1.32\,M & 0 \\
\texttt{interior\_0007} & mirrors & 214 & 4.3 & 698 & 2.85\,M & 51 \\
\texttt{interior\_0044} & supermarket & 376 & 6.5 & 1{,}831 & 4.48\,M & 43 \\
\bottomrule
\end{tabular}
\caption{The six scenes; the first three are meshes and the last three 3DGS scenes. \emph{Area} and \emph{Vol.}\ describe the space that the drone body can reach from its start, \emph{Ceil.}\ is the median ceiling height over this area, \emph{Ref.\ points} the size of the coverage reference, and \emph{Above 4\,m} the share of these points more than 4\,m above the floor.}
\label{supp:tab:scenes}
\end{table}

\begin{figure*}[t]
\centering
\includegraphics[width=\textwidth]{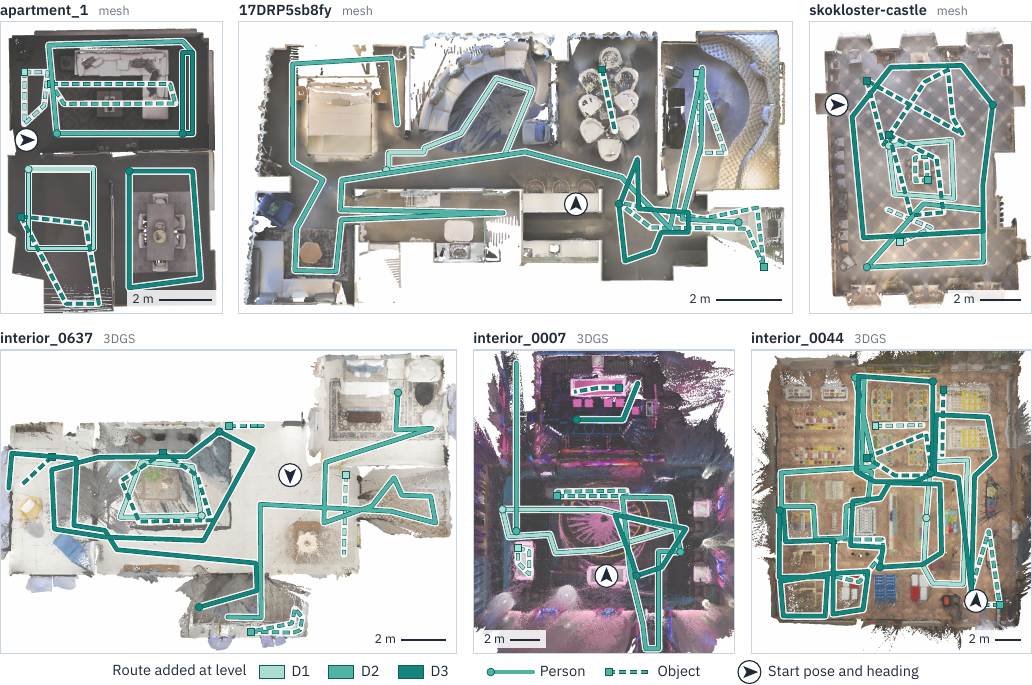}
\caption{Floor plans of the six scenes, with the mesh scenes in the top row and the 3DGS scenes in the bottom row. Each plan has its own scale and a bar of 2\,m. The routes are colored by the dynamic level that adds them, from light for D1 to dark for D3, with solid lines for people and dashed lines for objects and a mark at the first waypoint. The white disc is the start pose with the heading of the first camera.}
\label{supp:fig:scene_plans}
\end{figure*}

\begin{table*}[t]
\centering
\footnotesize
\setlength{\tabcolsep}{6pt}
\begin{tabular}{@{}lcccccccccccc@{}}
\toprule
 & \multicolumn{3}{c}{People / objects} & \multicolumn{3}{c}{$V_{\cup}$ (m$^3$)} & \multicolumn{3}{c}{$F_{\geq2}$ (\%)} & \multicolumn{3}{c}{Frames (\%)} \\
\cmidrule(lr){2-4}\cmidrule(lr){5-7}\cmidrule(lr){8-10}\cmidrule(lr){11-13}
Scene & D1 & D2 & D3 & D1 & D2 & D3 & D1 & D2 & D3 & D1 & D2 & D3 \\
\midrule
\texttt{apartment\_1} & 1/1 & 2/2 & 4/3 & 16 & 43 & 67 & 0.0 & 0.6 & 11.1 & 1.7 & 4.0 & 4.2 \\
\texttt{17DRP5sb8fy} & 1/1 & 2/2 & 3/3 & 17 & 70 & 77 & 0.0 & 10.4 & 16.2 & 1.3 & 1.8 & 5.7 \\
\texttt{skokloster-castle} & 1/1 & 2/2 & 3/4 & 22 & 44 & 96 & 0.0 & 6.0 & 12.9 & 0.4 & 1.3 & 3.9 \\
\texttt{interior\_0637} & 1/1 & 2/3 & 4/5 & 19 & 66 & 132 & 0.0 & 1.5 & 12.4 & 2.8 & 2.4 & 4.9 \\
\texttt{interior\_0007} & 1/1 & 3/2 & 5/3 & 38 & 92 & 109 & 0.0 & 7.3 & 17.9 & 0.7 & 1.2 & 1.6 \\
\texttt{interior\_0044} & 1/1 & 2/3 & 6/5 & 51 & 118 & 266 & 0.0 & 0.0 & 19.6 & 0.6 & 1.2 & 2.3 \\
\bottomrule
\end{tabular}
\caption{Dynamic levels of the six scenes over the 300\,s of a flight. $V_{\cup}$ is the volume that the people and objects sweep, and $F_{\geq2}$ the share of it that at least two of them visit. \emph{Frames} is the share of the recorded frames in which distractors cover more than a tenth of the image, averaged over the methods flown. D0 has no distractors.}
\label{supp:tab:dynamic_tiers}
\end{table*}

\paragraph{Scenes.}
The scenes differ by a factor of six in reachable plan area and by a factor of fourteen in reachable volume, and their ceilings are 2.4 to 6.5\,m high (Table~\ref{supp:tab:scenes}, Fig.~\ref{supp:fig:scene_plans}).
For the 3DGS scenes, we declare the physical interior as an axis-aligned box, because glossy floors and mirror walls render virtual geometry behind them.
Neither the drone nor the coverage reference may enter that space.
Every method starts from the same pose in a scene.

\paragraph{Dynamic levels.}
The levels are nested: each level keeps the distractors of the level below with their routes, speeds, and phases, and adds further ones.
People walk circuits through rooms and passages, and objects move on the floor, through the air, and along the walls.
Counts alone do not say how much of a scene the distractors affect, so Table~\ref{supp:tab:dynamic_tiers} also gives, over the 300\,s of a flight, the volume $V_{\cup}$ that the distractors sweep and the share $F_{\geq2}$ of this volume that at least two of them visit.
Both are largest at D3 in every scene, and the shared part can grow faster than the volume: from D2 to D3 in \texttt{17DRP5sb8fy}, the swept volume grows by a tenth and its shared part from 10 to 16\%.

\subsection{Scene Prior and Input Contracts}
\label{supp:sec:scene_knowledge}

This section documents the input contracts and the scene-agnostic box.

\paragraph{Contracts.}
A contract is declared by the adapter of a method, enforced by the platform, and written into the record of every flight: an input that is not declared is withheld, and every call of a simulator service is logged.
Table~\ref{tab:main_results} of the main paper marks which methods receive ground-truth poses, depth, and a box; the simulator values are those of the frames that a method captures itself, and only \method{} receives the IMU.
Two methods also query the simulator during a flight: ActiveGAMER asks for the depth at candidate views, and MAGICIAN for a collision test of a segment.
The evaluation data, namely the clean target views, the masks, and the reference geometry, stay on the side of the evaluator, with one declared exception: the released code of MAGICIAN loads surface samples of the scene, which it uses only to report its own coverage and not for planning.

\paragraph{Scene-agnostic box.}
A method that needs a box to allocate its map receives one that carries no information about the scene.
It measures $40\times40\times10$\,m and is placed relative to the takeoff pose, from $-20.1$ to $+19.9$\,m in both horizontal directions and from 2.1\,m below to 7.9\,m above it.
The box contains every scene of the suite from its takeoff pose, and it has to be this large to do so: a box of $20\times20\times10$\,m around the start would hold only 41\% of the reference surface of the largest scene.
The setting changes only the prior that a method is given, and the collision model, the distractors, the reference, and the evaluation are the same with either box.

\paragraph{Methods with the scene box.}
The released implementations of ActiveGAMER and MAGICIAN tie more than the extent of their map to the box, and they do not work with the scene-agnostic one.
By our reading of the code, ActiveGAMER counts the heights of its candidate views from the bottom of the box, so its candidates land outside the building or inside geometry.
MAGICIAN scales the scene to a unit world by the box and derives its pose lattice from it, so that with a 40\,m box one lattice step is 6.7\,m and no neighboring node is reachable in a straight line.
We do not retune an existing method, so both keep the ground-truth scene box, and their results are marked with $\dagger$ throughout; this concerns their released configurations and not the ideas behind them.

\paragraph{Settings of prior work.}
\begin{table}[t]
\centering
\footnotesize
\setlength{\tabcolsep}{2pt}
\resizebox{\columnwidth}{!}{%
\begin{tabular}{lcccccc}
\toprule
Method & Pose & Depth & Extent & Dyn. & Budget & DoF \\
\midrule
ActiveGS~\cite{jin2025activegs} & GT & RGB-D & Box & -- & Time$^{\ast}$ & 5 \\
ActiveGAMER~\cite{chen2025activegamer} & GT & RGB-D & Box$^{\P}$ & -- & Steps & 5$^{\P}$ \\
GAVIS~\cite{xue2026gavis} & GT$^{\P}$ & RGB-D & Box & -- & Steps & 3/6 \\
MAGICIAN~\cite{li2026magician} & GT & RGB-D & Box & -- & Steps & 3$^{\mathrm{d}}$/5$^{\mathrm{d}\P}$ \\
R3CON~\cite{jin2026r3recon} & GT$^{\P}$ & RGB-D & Box$^{\P}$ & -- & Time$^{\ast}$ & 5 \\
TRACE~\cite{zheng2026trace} & GT$^{\P}$ & RGB-D & Box$^{\P}$ & -- & Time$^{\ast}$ & 5 \\
Jiang \etal~\cite{jiang2025multimodal} & Est. & RGB-D & --$^{\P}$ & -- & Steps & 3$^{\mathrm{d}}$ \\
ActMVS~\cite{pu2026actmvs} & GT & Est. & Box$^{\P}$ & -- & Time & n.s. \\
DynActiveGS~\cite{duan2026dynactivegs} & Est.$^{\P}$ & RGB-D & n.s. & People & Steps & 3$^{\mathrm{d}}$$^{\P}$ \\
Goli \etal~\cite{goli2026recuriosity} & GT$^{\ddagger}$ & none$^{\ddagger}$ & -- & -- & Steps & 3$^{\mathrm{d}}$ \\
\midrule
\method{} on ActiveBench & Est. & Est. & -- & People, obj. & Live & 5 \\
\bottomrule
\end{tabular}}
\caption{Settings of the main simulation experiments in related work.
GT: simulator poses; RGB-D: rendered simulator depth; Est.: estimated by the method; n.s.: not stated.
\emph{Extent}: Box if a bounding box of the scene is an input.
\emph{DoF}: degrees of freedom of the viewpoint, 3 for planar position and yaw, 5 with height and pitch, 6 for a full pose ($^{\mathrm{d}}$: discrete actions).
\emph{Live}: one clock on which the scene, sensing, and motion continue during computation.
$^{\ast}$Measured mapping and planning time plus travel time modeled from path length, in a static scene.
$^{\P}$Implied by the setup or taken from the official code.
$^{\ddagger}$RGB only and no map, but discrete actions executed exactly by the simulator, and simulator pose and depth used in training.}
\label{supp:tab:related_settings}
\end{table}
Table~\ref{supp:tab:related_settings} lists what representative methods of prior work are given in their main simulation experiments: seven of the ten receive the extent of the scene as a bounding box, in four cases only in the released code or configuration.
In all of these settings, computation either is not charged or is charged in a static scene.

\subsection{Scoring}
\label{supp:sec:benchmark_metrics}

This section gives the numbers that are needed to reproduce the common backend, the held-out views, the coverage reference, and the scoring of native maps.

\paragraph{Common backend.}
The backend is 3D Gaussian splatting~\cite{kerbl2023gaussiansplatting} as implemented in gsplat~\cite{ye2025gsplat}, with one recipe for every method.
It selects frames greedily from the recorded stream with at least 1\,s between them, about 285 training views for a flight of 300\,s, and trains for 3{,}000 iterations at $640\times480$.
It uses the recorded frames as they are, with the distractors in them, and the poses that it is given never reach a method during the flight.

\begin{figure*}[t]
\centering
\includegraphics[width=\textwidth]{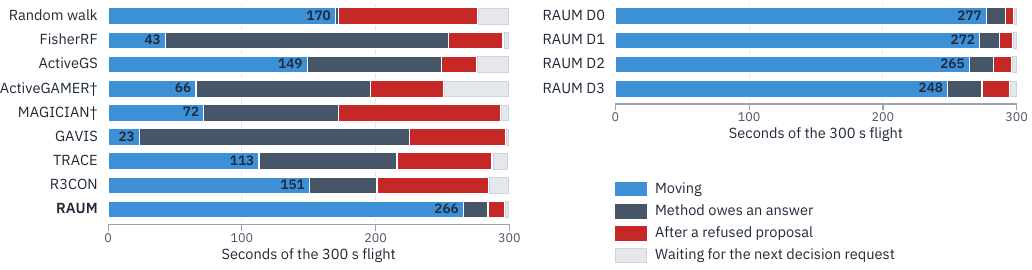}
\caption{Time split of a flight. \emph{Left:} one bar per method, averaged over all of its flights, with the four states of the thinking overhead: \emph{move}, \emph{method} (the method owes an answer), \emph{refused} (the time after a refused proposal), and \emph{platform} (the wait for the next decision request). The number in a bar is the seconds in motion. \emph{Right:} \method{} at each dynamic level, on the same scale. The bar of TRACE is slightly shorter because one of its flights ended early. $\dagger$ indicates methods that use the scene box.}
\label{supp:fig:time_split}
\end{figure*}

\paragraph{Views.}
All views were fixed before any method flew, and every output is compared with a clean render of the scene without distractors, always over the whole image.
The 144 \emph{cube views} of a scene measure appearance over the whole scene: 4{,}000 navigable points are thinned by farthest-point sampling to 24 positions away from walls and furniture, each with the six faces of a cube ($90^\circ$, $512\times512$), and a position is kept only if every face sees scene geometry on at least half of its pixels.
The \emph{regional views} use the recording camera and come from 160 candidates per scene: two thirds spread over the navigable space by farthest-point sampling and looking level, up, or down, and one third placed 0.8 to 3\,m from the routes of the distractors and aimed at them.
Each view is rendered with the distractors of a level at every second of the 300\,s; it is \emph{severe} at that level if the distractors cover at least 40\% of the image over these times together, and \emph{clean} if they never cover any of it and none comes within 0.25\,m of the surfaces that it sees.
Up to 20 views that are clean at every level and up to 20 severe views per level are selected from the candidates by farthest-point sampling of their positions.
Every view is labeled at every level by the two rules above, and the masks serve only this labeling; the views of regions that distractors pass through, on which the main paper reports a PSNR, are the views that are severe at the level of the flight, between 20 and 45 per scene and level (Table~\ref{supp:tab:sevclean}).

\paragraph{Coverage reference.}
The reference views lie on a 1\,m lattice at the start height and 1\,m above it, with four yaw and four pitch directions each, and Table~\ref{supp:tab:scenes} gives the resulting number of reference points.
In the 3DGS scenes the reference is restricted to the declared interior.
Coverage is compared within a scene only, because the depth of rendered Gaussians depends on the viewpoint, so that a frame confirms a reference point of a 3DGS scene less often than one of a mesh.
The whole recorded stream is scored, and not only the frames that the common backend selects.

\paragraph{Native maps and poses.}
A native map lives in the frame of its method.
For a method without given poses, the evaluator fixes the frame by the first camera: one rigid transform, without scale, maps the estimated pose of the earliest keyframe onto its true pose, and the map is rendered through it.
Errors of the estimated poses and of the metric scale therefore remain in the score, and the pose error that we report for \method{} is the RMSE of its keyframe poses under the same alignment.
A map that is refined after the deadline is a third output, labeled as such and not ranked.

\subsection{Compared Methods, Repeats, and Completion}
\label{supp:sec:exp_setup}

This section documents how the compared methods are run and how repeated flights are handled.

\paragraph{Adapters.}
Each existing method runs its released code behind one adapter, which translates the messages of the platform and leaves the algorithm unchanged: we add no retry logic, do not tune a method to the benchmark, and keep the sensing it was designed with and every simulator service that its code calls.
The benchmark sets two things and declares them: a parameter of a method for its obstacle clearance or its pitch limit is set to the drone of Table~\ref{supp:tab:protocol}, and FisherRF and GAVIS, which are scoring criteria without an acquisition loop of their own, score 50 candidate views per decision that the benchmark samples within 2\,m in the free space seen in the captured depth.
Seven of the eight baselines are blocking methods (Table~\ref{supp:tab:protocol}).
For five of the seven this is their own loop: ActiveGS, R3CON, and TRACE budget a mission as mapping time plus planning time plus travel time, and ActiveGAMER and MAGICIAN proceed view by view under a step budget.
\method{} is the only method with a planner that keeps perceiving and planning while a command runs.

\paragraph{Repeats and completion.}
Every cell is flown three times with the same seed; on a real clock the repeats still differ, and the $\pm$ of our tables is their spread.
A flight that was disturbed from outside, or in which the method itself failed, is flown again under rules that were fixed before any score was read.
A cell that still has no valid flight is reported as missing and is not scored as zero, which is the case for GAVIS in \texttt{skokloster-castle} at D1 and D2, so 642 of the 648 flights are valid (Table~\ref{supp:tab:fidelity}).
Planners without randomness repeat almost exactly in a static scene: the three flights of R3CON at D0 lie within 0.1 point of coverage in five of the six scenes, so three repeats there are close to one sample.

\section{Time Distribution}
\label{supp:sec:time}

This section accounts for the 300\,s of a flight for every method and estimates how the result would change with the speed of computation.

\subsection{Time Split of a Flight}
\label{supp:sec:time_split}

\begin{table}[t]
\centering
\footnotesize
\setlength{\tabcolsep}{6pt}
\begin{tabular}{@{}lrrrr@{}}
\toprule
 & & Refused & Path & Pause \\
Method & Requests & (\%) & (m) & (s) \\
\midrule
Random walk & 599 & 37 & 35.3 & \textbf{0.02} \\
FisherRF & 20 & \textbf{18} & 19.1 & 12.3 \\
ActiveGS & 110 & \textbf{18} & 33.3 & 1.01 \\
ActiveGAMER$^{\dagger}$ & 318 & 33 & 20.6 & 0.06 \\
MAGICIAN$^{\dagger}$ & 58 & 58 & 30.5 & 3.51 \\
GAVIS & 12 & 27 & 10.5 & 22.6 \\
TRACE & 73 & 42 & 25.8 & 2.21 \\
R3CON & 139 & 59 & 54.8 & 0.63 \\
\midrule
\method{} & 520 & 31 & \textbf{61.5} & 0.04 \\
\bottomrule
\end{tabular}
\caption{Decisions and motion per flight, averaged over all flights of a method. \emph{Requests} are the decision requests that a method answers, \emph{Refused} is the share of its checked proposals that the safety check refuses, pooled over the flights, and \emph{Pause} is the median time from a request to its answer. $\dagger$ indicates methods that use the scene box.}
\label{supp:tab:execution}
\end{table}

Two kinds of methods lose time in two different ways (Fig.~\ref{supp:fig:time_split}, Table~\ref{supp:tab:execution}).
The first kind loses it to computing.
FisherRF and GAVIS spend more than two thirds of a flight on their answers and answer only 20 and 12 requests in a flight; ActiveGS, TRACE, and ActiveGAMER compute for between two thirds of and twice the time that they move.
The second kind loses it to proposals that the safety check refuses.
The random walk hardly computes, but more than a third of its proposals are refused, and each one costs it the rest of a decision slot.
R3CON and MAGICIAN lose more time after refused proposals than to the computing that leads to a motion.
Across the methods, between 18 and 59\% of the checked proposals are refused.

\method{} avoids both losses in the same way.
It is asked every half second while its command runs, and it answers without stopping, so its computing overlaps its motion and a refused proposal costs it one decision slot and not a planning pause.
It moves for 266 of the 300\,s and flies the longest path, and the remaining half minute is split between answers at rest and refused proposals.
A low overhead thus does not come from a fast planner alone: the random walk computes the least and still stands still for more than a third of the flight, whereas \method{} computes all the time.
What separates it from the other methods is the overlap of computing and motion, not the amount of computing.

The right part of Fig.~\ref{supp:fig:time_split} shows what distractors take away.
From D0 to D3, the overhead of \method{} rises from $W=0.07$ to $0.19$.
The number of requests and the time to answer one stay the same at every level, so the additional standstill comes from the proposals that are refused, about four times as many at D3 as at D0, and from the planning that follows them, not from slower answers.

\begin{table*}[t]
\centering
\footnotesize
\setlength{\tabcolsep}{3pt}
\resizebox{\textwidth}{!}{%
\begin{tabular}{lcccccccccc}
\toprule
Method & \shortstack{\texttt{apartment}\\\texttt{\_1}} & \shortstack{\texttt{17DRP}\\\texttt{5sb8fy}} & \shortstack{\texttt{skokloster}\\\texttt{-castle}} & \shortstack{\texttt{interior}\\\texttt{\_0637}} & \shortstack{\texttt{interior}\\\texttt{\_0007}} & \shortstack{\texttt{interior}\\\texttt{\_0044}} & D0 & D1 & D2 & D3 \\
\midrule
Random walk & 57.8 $\pm$ 1.8 & 59.1 $\pm$ 2.1 & 57.0 $\pm$ 10.7 & 20.0 $\pm$ 7.9 & 17.1 $\pm$ 0.9 & 7.4 $\pm$ 0.8 & 39.3 $\pm$ 6.0 & 34.8 $\pm$ 6.6 & 32.9 $\pm$ 6.7 & 38.7 $\pm$ 4.2 \\
FisherRF & 46.5 $\pm$ 3.2 & 35.9 $\pm$ 1.1 & 45.6 $\pm$ 3.7 & 30.3 $\pm$ 0.5 & 11.1 $\pm$ 1.7 & 7.4 $\pm$ 1.3 & 28.8 $\pm$ 1.9 & 31.0 $\pm$ 0.8 & 31.0 $\pm$ 2.8 & 27.1 $\pm$ 1.9 \\
ActiveGS & \underline{81.2} $\pm$ 7.1 & 58.6 $\pm$ 0.2 & 84.5 $\pm$ 3.5 & \underline{50.5} $\pm$ 2.2 & 24.7 $\pm$ 0.8 & 13.3 $\pm$ 1.1 & \underline{53.9} $\pm$ 2.6 & 53.7 $\pm$ 1.6 & 49.9 $\pm$ 4.8 & 51.0 $\pm$ 1.0 \\
ActiveGAMER$^{\dagger}$ & 56.0 $\pm$ 1.4 & 63.0 $\pm$ 2.9 & 67.6 $\pm$ 0.9 & 33.8 $\pm$ 1.5 & 19.6 $\pm$ 0.1 & 11.2 $\pm$ 0.0 & 44.1 $\pm$ 0.1 & 40.7 $\pm$ 0.6 & 43.5 $\pm$ 2.9 & 39.2 $\pm$ 1.9 \\
MAGICIAN$^{\dagger}$ & 47.5 $\pm$ 4.0 & 30.7 $\pm$ 1.9 & 58.3 $\pm$ 3.3 & 8.0 $\pm$ 0.0 & 21.0 $\pm$ 0.8 & 16.7 $\pm$ 0.5 & 33.5 $\pm$ 0.1 & 31.8 $\pm$ 0.3 & 28.0 $\pm$ 2.7 & 28.3 $\pm$ 1.6 \\
GAVIS & 41.7 $\pm$ 2.5 & 36.2 $\pm$ 0.6 & 41.3 $\pm$ 3.5 & 28.9 $\pm$ 1.6 & 8.6 $\pm$ 0.3 & 5.6 $\pm$ 0.5 & 30.2 $\pm$ 0.8 & 26.2 $\pm$ 2.7 & 20.3 $\pm$ 0.4 & 25.5 $\pm$ 1.2 \\
TRACE & 61.5 $\pm$ 4.7 & 48.5 $\pm$ 3.0 & 74.4 $\pm$ 0.5 & 39.9 $\pm$ 1.8 & 10.8 $\pm$ 2.2 & 12.2 $\pm$ 1.2 & 39.2 $\pm$ 1.9 & 41.1 $\pm$ 1.2 & 42.1 $\pm$ 3.3 & 42.5 $\pm$ 0.7 \\
R3CON & 72.3 $\pm$ 4.9 & \underline{63.7} $\pm$ 5.1 & \underline{88.7} $\pm$ 0.2 & \textbf{57.8} $\pm$ 2.3 & \textbf{29.2} $\pm$ 2.8 & \textbf{40.6} $\pm$ 2.1 & 53.0 $\pm$ 0.0 & \textbf{61.8} $\pm$ 2.3 & \textbf{60.4} $\pm$ 1.2 & \textbf{59.7} $\pm$ 4.6 \\
\midrule
\method{} & \textbf{88.5} $\pm$ 4.1 & \textbf{71.2} $\pm$ 3.7 & \textbf{89.9} $\pm$ 2.1 & 49.7 $\pm$ 2.4 & \underline{26.4} $\pm$ 3.3 & \underline{29.1} $\pm$ 2.8 & \textbf{62.5} $\pm$ 2.6 & \underline{59.1} $\pm$ 2.0 & \underline{57.9} $\pm$ 4.2 & \underline{57.0} $\pm$ 3.1 \\
\bottomrule
\end{tabular}}
\caption{Coverage (\%) per scene and per dynamic level under the standard protocol, as the mean of the three repeat means $\pm$ their standard deviation. The scene columns average the four levels, and the level columns average the six scenes. GAVIS has no valid flight in \texttt{skokloster-castle} at D1 and D2, so its value there averages D0 and D3, and its D1 and D2 values average the other five scenes. $\dagger$ indicates methods that use the scene box.}
\label{supp:tab:per_scene_cov}
\end{table*}

\begin{table*}[t]
\centering
\footnotesize
\setlength{\tabcolsep}{3pt}
\resizebox{\textwidth}{!}{%
\begin{tabular}{lcccccccccc}
\toprule
Method & \shortstack{\texttt{apartment}\\\texttt{\_1}} & \shortstack{\texttt{17DRP}\\\texttt{5sb8fy}} & \shortstack{\texttt{skokloster}\\\texttt{-castle}} & \shortstack{\texttt{interior}\\\texttt{\_0637}} & \shortstack{\texttt{interior}\\\texttt{\_0007}} & \shortstack{\texttt{interior}\\\texttt{\_0044}} & D0 & D1 & D2 & D3 \\
\midrule
Random walk & 19.42 $\pm$ 0.19 & 17.07 $\pm$ 0.28 & 15.82 $\pm$ 1.48 & 7.80 $\pm$ 2.15 & 14.53 $\pm$ 0.39 & 11.36 $\pm$ 0.41 & 15.64 $\pm$ 1.12 & 14.44 $\pm$ 0.84 & 13.32 $\pm$ 1.05 & 13.94 $\pm$ 0.59 \\
FisherRF & 18.90 $\pm$ 0.99 & 10.87 $\pm$ 0.39 & 14.53 $\pm$ 0.27 & 15.85 $\pm$ 1.24 & 15.88 $\pm$ 0.86 & 11.87 $\pm$ 0.53 & 14.53 $\pm$ 0.56 & 15.33 $\pm$ 0.29 & 14.46 $\pm$ 0.97 & 14.27 $\pm$ 0.30 \\
ActiveGS & \underline{25.91} $\pm$ 0.59 & \underline{18.28} $\pm$ 0.18 & \underline{22.13} $\pm$ 0.14 & \textbf{21.46} $\pm$ 0.41 & 18.18 $\pm$ 0.29 & 14.14 $\pm$ 0.82 & \underline{20.46} $\pm$ 0.73 & 20.06 $\pm$ 0.61 & 19.81 $\pm$ 0.68 & 19.73 $\pm$ 0.34 \\
ActiveGAMER$^{\dagger}$ & 20.32 $\pm$ 0.57 & 16.96 $\pm$ 0.24 & 18.69 $\pm$ 0.21 & 15.52 $\pm$ 0.34 & 17.61 $\pm$ 0.07 & 13.42 $\pm$ 0.17 & 17.63 $\pm$ 0.05 & 17.27 $\pm$ 0.56 & 17.10 $\pm$ 0.67 & 16.35 $\pm$ 0.09 \\
MAGICIAN$^{\dagger}$ & 20.25 $\pm$ 0.68 & 9.54 $\pm$ 0.50 & 15.79 $\pm$ 0.85 & 4.34 $\pm$ 0.00 & \textbf{19.74} $\pm$ 0.04 & 18.55 $\pm$ 0.16 & 15.52 $\pm$ 0.03 & 14.99 $\pm$ 0.40 & 14.22 $\pm$ 0.76 & 14.08 $\pm$ 0.55 \\
GAVIS & 16.87 $\pm$ 0.35 & 10.62 $\pm$ 0.19 & 13.74 $\pm$ 0.34 & 14.02 $\pm$ 1.16 & 14.79 $\pm$ 0.38 & 11.35 $\pm$ 0.14 & 14.27 $\pm$ 0.19 & 13.65 $\pm$ 0.42 & 12.89 $\pm$ 0.77 & 13.29 $\pm$ 0.40 \\
TRACE & 22.69 $\pm$ 0.62 & 15.85 $\pm$ 0.68 & 20.19 $\pm$ 0.50 & 19.03 $\pm$ 0.74 & 14.17 $\pm$ 0.64 & 13.37 $\pm$ 0.32 & 17.78 $\pm$ 0.23 & 17.32 $\pm$ 0.20 & 17.54 $\pm$ 0.22 & 17.56 $\pm$ 0.29 \\
R3CON & 22.89 $\pm$ 0.65 & 16.00 $\pm$ 0.98 & 21.63 $\pm$ 0.45 & \underline{20.42} $\pm$ 0.62 & 17.32 $\pm$ 0.34 & \textbf{20.74} $\pm$ 0.34 & 18.79 $\pm$ 0.06 & \underline{20.41} $\pm$ 0.50 & \underline{20.09} $\pm$ 0.23 & \underline{20.05} $\pm$ 0.60 \\
\midrule
\method{} & \textbf{27.55} $\pm$ 0.90 & \textbf{19.04} $\pm$ 0.44 & \textbf{22.93} $\pm$ 0.53 & 19.72 $\pm$ 0.34 & \underline{18.33} $\pm$ 0.41 & \underline{18.99} $\pm$ 0.62 & \textbf{21.96} $\pm$ 0.52 & \textbf{21.11} $\pm$ 0.37 & \textbf{20.66} $\pm$ 0.42 & \textbf{20.63} $\pm$ 0.31 \\
\bottomrule
\end{tabular}}
\caption{PSNR (dB) under the common backend per scene and per dynamic level, in the layout of Table~\ref{supp:tab:per_scene_cov}.}
\label{supp:tab:per_scene_psnr}
\end{table*}

\subsection{Coverage over Time}
\label{supp:sec:coverage_time}

\begin{figure}[t]
\centering
\includegraphics[width=\columnwidth]{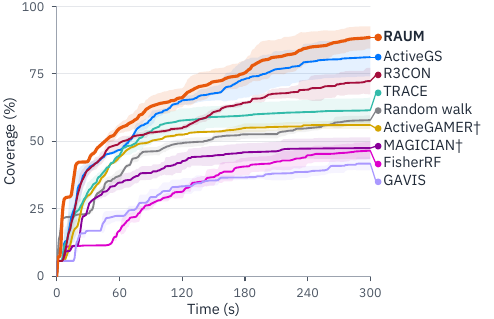}
\caption{Coverage over time in \texttt{apartment\_1}. Each curve is the mean of the 12 flights of a method (four levels, three repeats), and the bands show the standard deviation of the repeat means. $\dagger$ indicates methods that use the scene box.}
\label{supp:fig:coverage_time}
\end{figure}

Time in motion turns into coverage throughout a flight and not only at its end (Fig.~\ref{supp:fig:coverage_time}).
In \texttt{apartment\_1}, a multi-room scene, \method{} is ahead from the first minute, when the turn of its takeoff gives it a first look around, and it stays ahead to the deadline.
ActiveGS comes closest after about two minutes, and the methods that pause for many seconds per decision rise in a few steps.

\subsection{Hardware Impact}
\label{supp:sec:whatif}

\begin{figure}[t]
\centering
\includegraphics[width=\columnwidth]{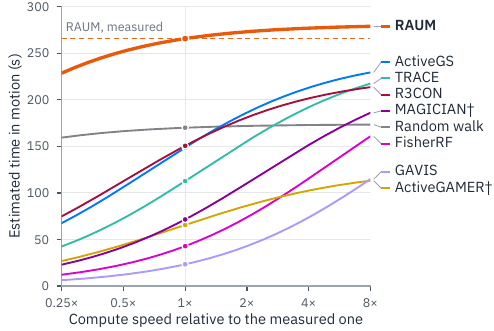}
\caption{Estimated seconds in motion at a quarter to eight times the measured speed of computation. The estimate scales the seconds in which the drone waits for an answer and keeps the decisions, the refusals, and the motions as measured. The dots at $1\times$ are the measured values, and the dashed line is the measured time in motion of \method{}. $\dagger$ indicates methods that use the scene box.}
\label{supp:fig:whatif}
\end{figure}

A live clock ties a result to the computer on which it was measured, so we estimate how the time in motion would change with the speed of computation (Fig.~\ref{supp:fig:whatif}).
The estimate is of first order.
It scales the seconds in which the drone waits for an answer, including the answers whose proposals are then refused, and it lets a method fit correspondingly more decisions into its 300\,s. The decisions themselves, the share of refused proposals, the length of each motion, and the world stay as they were.
Only 5\% of a flight of \method{} depends on the speed of computation in this sense, against 34 to 91\% for the seven prior methods.
\method{} therefore stays first over the whole range of the figure, while the baselines change places among themselves.
More importantly, no baseline reaches the 266\,s that \method{} is measured to move, at any speed-up.
At eight times its speed, the best baseline moves 229\,s, and with instant answers the best one would at most draw level, at 265\,s, because the time lost after refused proposals and the wait for the decision grid remain.
The estimate does not model computing that overlaps motion and would start to block the drone if it became slower than the motion itself, so it is optimistic for \method{} below the measured speed.

\section{Results per Scene and per Level}
\label{supp:sec:per_scene}

\begin{table*}[t]
\centering
\footnotesize
\begin{minipage}[t]{0.40\textwidth}
\centering
\setlength{\tabcolsep}{5pt}
\begin{tabular}[t]{@{}lcc@{}}
\toprule
Method & Severe & Clean \\
\midrule
Random walk & 15.44 $\pm$ 0.42 & 14.29 $\pm$ 0.36 \\
FisherRF & 16.06 $\pm$ 0.43 & 13.48 $\pm$ 0.20 \\
ActiveGS & \underline{21.13} $\pm$ 0.40 & 18.79 $\pm$ 0.63 \\
ActiveGAMER$^{\dagger}$ & 18.53 $\pm$ 0.20 & 16.00 $\pm$ 0.07 \\
MAGICIAN$^{\dagger}$ & 15.98 $\pm$ 0.15 & 12.82 $\pm$ 0.11 \\
GAVIS & 14.56 $\pm$ 0.33 & 12.60 $\pm$ 0.18 \\
TRACE & 19.38 $\pm$ 0.48 & 16.59 $\pm$ 0.20 \\
R3CON & 19.54 $\pm$ 0.33 & \textbf{20.10} $\pm$ 0.67 \\
\midrule
\method{} & \textbf{22.43} $\pm$ 0.23 & \underline{19.77} $\pm$ 0.22 \\
\bottomrule
\end{tabular}
\end{minipage}\hfill
\begin{minipage}[t]{0.56\textwidth}
\centering
\setlength{\tabcolsep}{4pt}
\begin{tabular}[t]{@{}lcccccc@{}}
\toprule
 & \multicolumn{3}{c}{Severe views} & \multicolumn{3}{c}{Clean views} \\
\cmidrule(lr){2-4}\cmidrule(lr){5-7}
Scene & D1 & D2 & D3 & D1 & D2 & D3 \\
\midrule
\texttt{apartment\_1} & 6 & 26 & 29 & 27 & 15 & 8 \\
\texttt{17DRP5sb8fy} & 2 & 7 & 7 & 14 & 4 & 3 \\
\texttt{skokloster-castle} & 20 & 30 & 41 & 24 & 23 & 20 \\
\texttt{interior\_0637} & 20 & 33 & 43 & 26 & 22 & 20 \\
\texttt{interior\_0007} & 20 & 32 & 37 & 31 & 22 & 20 \\
\texttt{interior\_0044} & 13 & 29 & 38 & 31 & 21 & 20 \\
\bottomrule
\end{tabular}
\end{minipage}
\caption{PSNR on the regional views. \emph{Left:} PSNR (dB) under the common backend on the severe and on the clean views at D1 to D3 on the six scenes. For each flight, the PSNR is averaged over the views that are severe, or clean, at the level of the flight, and the table reports the mean of the three repeat means $\pm$ their standard deviation. $\dagger$ indicates methods that use the scene box. \emph{Right:} number of severe and of clean views per scene and level.}
\label{supp:tab:sevclean}
\end{table*}

Tables~\ref{supp:tab:per_scene_cov} and~\ref{supp:tab:per_scene_psnr} give the coverage and the PSNR of the common backend per scene and per dynamic level, and Table~\ref{supp:tab:accuracy} the native map of \method{} per scene.
\method{} has the highest coverage in the three mesh scenes, and R3CON in the three 3DGS scenes.
In \texttt{interior\_0637}, where \method{} ranks third, it starts planning late, at about 47\,s instead of 25\,s, because every flight there needs a second takeoff stroke (Sec.~\ref{supp:sec:method_perception}).
It also flies a shorter path there than R3CON, 53 against 69\,m.
At the static level D0, \method{} leads by 8.6 points, with 62.5\% against 53.9\% for ActiveGS.
At D1 to D3, R3CON has the highest coverage.
The coverage of \method{} falls with the level as more of its motions are refused for a distractor (Fig.~\ref{supp:fig:time_split}, right), and that of R3CON is low only at D0, where its flights in \texttt{apartment\_1} are caught in refused proposals (Sec.~\ref{supp:sec:levels}).
Under the common backend, the images of \method{} reconstruct best at every level and in the three mesh scenes.
On the regional views (Table~\ref{supp:tab:sevclean}), \method{} is highest on the severe views, 1.3\,dB above ActiveGS, and on the clean views R3CON is highest and \method{} second.

\paragraph{High ceilings.}
In \texttt{interior\_0044} and \texttt{interior\_0007}, about half of the reference surface lies more than 4\,m above the floor (Table~\ref{supp:tab:scenes}).
We split the coverage in \texttt{interior\_0044} by height with a line-of-sight test against the reference, which agrees with the benchmark coverage within 0.9 points.
Below 4\,m, \method{} and R3CON observe the same amount, 19.8 and 20.0 points of the reference, and above it they observe 8.4 and 19.9 points.
The difference is where the camera looks.
R3CON pitches its camera above $+20^\circ$ in 52\% of its frames in this hall and in 75\% in \texttt{interior\_0007}, and \method{} in 14 and 10\%.
The gap in \texttt{interior\_0044} is thus a matter of looking up and not of how much the drone moves.

\section{Scene Prior}
\label{supp:sec:prior}

This section measures, on flights that are paired with and without the scene box, why R3CON loses 15.7 points of coverage without it (Sec.~\ref{sec:exp_clock}).

\begin{table}[t]
\centering
\footnotesize
\setlength{\tabcolsep}{3pt}
\begin{tabular}{@{}lcccccccc@{}}
\toprule
 & \multicolumn{2}{c}{Coverage (\%)} & \multicolumn{2}{c}{PSNR (dB)} & \multicolumn{2}{c}{In motion (s)} & \multicolumn{2}{c}{Refused (s)} \\
\cmidrule(lr){2-3}\cmidrule(lr){4-5}\cmidrule(lr){6-7}\cmidrule(lr){8-9}
Method & with & w/o & with & w/o & with & w/o & with & w/o \\
\midrule
FisherRF & 27.2 & 24.8 & 15.05 & 14.19 & 44 & 39 & 34 & 67 \\
ActiveGS & 46.6 & 42.3 & 19.52 & 18.94 & 156 & 156 & 25 & 26 \\
GAVIS & 27.2 & 23.9 & 14.65 & 13.43 & 32 & 21 & 56 & 89 \\
TRACE & 35.8 & 34.9 & 18.27 & 16.74 & 143 & 113 & 35 & 77 \\
R3CON & 65.4 & 49.7 & 21.91 & 18.83 & 166 & 129 & 66 & 113 \\
\bottomrule
\end{tabular}
\caption{Scene prior: the five box-using methods with and without (w/o) the ground-truth scene box in \texttt{apartment\_1}, \texttt{17DRP5sb8fy}, \texttt{interior\_0007}, and \texttt{interior\_0044} at four levels, one flight per cell. Without it they receive the scene-agnostic box, and these flights are the first repeat of the comparison. \emph{In motion} and \emph{Refused} are the seconds per flight in these two states. In the 3DGS scenes the scene box is the declared interior, and the PSNR of R3CON with the scene box averages 15 of the 16 cells.}
\label{supp:tab:scene_prior}
\end{table}

The five box-using methods that fly with the scene-agnostic box (Sec.~\ref{supp:sec:scene_knowledge}) are flown twice, with the ground-truth scene box and without it, and nothing else differs between the two flights (Table~\ref{supp:tab:scene_prior}, Fig.~\ref{fig:scene_prior} of the main paper).

\paragraph{R3CON without the box.}
Without the scene box, R3CON loses coverage because it stands still: it moves less, and the time that it loses goes to refused proposals (Table~\ref{supp:tab:scene_prior}).
The reason for the refusals changes with the box.
Without it, 53\% of the refused proposals lead into unknown space or outside the known free space, against 8\% with the scene box.
The two settings move alike for the first two minutes, and the gap opens from the third minute on.

Two scenes carry the loss, each in its own way.
In \texttt{interior\_0007}, with its high ceiling, 91\% of the refused motions climb above the building, into the overhead volume of a box that is larger than the scene, and the drone moves for only 8\,s of the last two minutes.
In \texttt{17DRP5sb8fy}, the refused motions stay inside the building, press against the walls, and are proposed again from the same spot.
In both cases the planner is drawn toward unknown volume that the drone cannot enter, the safety check refuses those motions, and the drone stands still for much of the second half of the flight.

\paragraph{Other methods.}
For the other four methods, the differences are within the variation of single flights and not of one sign across the scenes.

\section{Dynamic Distractors}
\label{supp:sec:dynamics}

This section shows how the dynamic levels act on a flight, what happens when a drone and a distractor meet, and what stays in the maps.

\subsection{Effect of the Levels}
\label{supp:sec:levels}

\begin{table}[t]
\centering
\footnotesize
\setlength{\tabcolsep}{6pt}
\begin{tabular}{@{}lcc@{}}
\toprule
 & \multicolumn{2}{c}{Change from D0 to D3} \\
\cmidrule(lr){2-3}
Method & In motion (s) & Path (m) \\
\midrule
Random walk & $-61$ & $-11.2$ \\
FisherRF & $-3$ & $-1.9$ \\
ActiveGS & $-11$ & $-2.1$ \\
ActiveGAMER$^{\dagger}$ & $-7$ & $-2.6$ \\
MAGICIAN$^{\dagger}$ & $-18$ & $-6.8$ \\
GAVIS & $-7$ & $-3.8$ \\
TRACE & $-23$ & $+0.7$ \\
R3CON & $+22$ & $+8.8$ \\
\midrule
\method{} & $-29$ & $-9.0$ \\
\bottomrule
\end{tabular}
\caption{Effect of the dynamic levels on the six scenes: change of the time in motion and of the path per flight from D0 to D3. $\dagger$ indicates methods that use the scene box.}
\label{supp:tab:levels}
\end{table}

Distractors fill little of what a drone records.
The last column of Table~\ref{supp:tab:dynamic_tiers} gives the share of the recorded frames in which distractors cover more than a tenth of the image: on average over the scenes, it is 1.2\% at D1, 2.0\% at D2, and 3.8\% at D3, and a frame has 0.7 to 1.9\% of its pixels on distractors.
What the distractors change is the motion of a drone (Table~\ref{supp:tab:levels}).
No motion is refused because of a distractor at D0, and at D3 the share lies between 8 and 30\% for every method.
The drones consequently move less: from D0 to D3, the time in motion falls for eight of the nine methods and the path shortens for seven.
Coverage follows for most methods, and for \method{} and ActiveGS it falls in every scene.
The same three methods lead in coverage at D0 and at D3.

R3CON is the exception: at D0 in \texttt{apartment\_1}, its flights repeat one loop of refused proposals, move the drone by 8\,m in 300\,s, and cover 46.3\% of the scene, against 72.5 to 90.8\% at D1 to D3.
Without this scene, the coverage of R3CON changes little from D0 to D3 and without a common sign across the scenes.

\subsection{Encounters}
\label{supp:sec:encounters}

\begin{table}[t]
\centering
\footnotesize
\setlength{\tabcolsep}{4pt}
\begin{tabular}{@{}lccc@{}}
\toprule
 & Clean / refused / & Time lost & At rest in / \\
Method & contact (\%) & (s) & out (\%) \\
\midrule
Random walk & 46 / 8 / 46 & 4.6 & 56 / 42 \\
FisherRF & 74 / 3 / 23 & 7.0 & 89 / 85 \\
ActiveGS & 79 / 5 / 16 & 3.9 & 55 / 50 \\
ActiveGAMER$^{\dagger}$ & 56 / 12 / 32 & 5.5 & 81 / 78 \\
MAGICIAN$^{\dagger}$ & \textbf{80} / 6 / 15 & 5.9 & 80 / 76 \\
GAVIS & 72 / 1 / 27 & 8.3 & 94 / 92 \\
TRACE & 55 / 5 / 40 & 5.5 & 70 / 61 \\
R3CON & 79 / 9 / \textbf{12} & 3.2 & 50 / 48 \\
\midrule
\method{} & 74 / 10 / 16 & \textbf{1.3} & \textbf{23} / \textbf{10} \\
\bottomrule
\end{tabular}
\caption{Encounters at D1 to D3, the intervals with a distractor within 1.5\,m of the drone. An encounter ends in a \emph{contact}, counts as \emph{refused} if a proposal in it is refused because of a distractor, and is \emph{clean} otherwise. \emph{Time lost} is the time per encounter in which no command executes, and \emph{At rest} the share of such time inside and outside encounters. $\dagger$ indicates methods that use the scene box.}
\label{supp:tab:encounters}
\end{table}

\begin{table*}[t]
\centering
\footnotesize
\setlength{\tabcolsep}{6pt}
\begin{tabular}{@{}lcccc@{}}
\toprule
 & \multicolumn{2}{c}{Occupied / floaters (\%)} & \multicolumn{2}{c}{Excess, native map (points)} \\
\cmidrule(lr){2-3}\cmidrule(lr){4-5}
Method & Native & Common & People & Objects \\
\midrule
Random walk & -- & 1.01 / 1.44 & -- & -- \\
FisherRF & 2.38 / 1.43 & 1.98 / 1.43 & $+0.55$ / $+0.92$ / $+0.93$ & $+0.95$ / $+0.49$ / \textbf{\boldmath$-0.48$} \\
ActiveGS & 1.38 / 0.05 & 0.57 / 0.41 & $+0.75$ / $+0.90$ / $+1.25$ & $+2.65$ / $+3.81$ / $+2.04$ \\
ActiveGAMER$^{\dagger}$ & \textbf{0.27} / \textbf{0.00} & 0.73 / 1.02 & $+0.37$ / $+0.19$ / $+0.26$ & $+0.53$ / $+0.78$ / $+0.53$ \\
MAGICIAN$^{\dagger}$ & -- & \textbf{0.19} / 0.38 & -- & -- \\
GAVIS & 1.01 / 0.20 & 2.77 / 1.70 & $-1.16$ / $+0.42$ / $+0.63$ & \textbf{\boldmath$-0.66$} / $+1.01$ / $+0.51$ \\
TRACE & 4.67 / 0.13 & 0.68 / 1.55 & $+2.39$ / $+3.46$ / $+4.45$ & $+6.61$ / $+8.47$ / $+5.09$ \\
R3CON & -- & 0.27 / \textbf{0.03} & -- & -- \\
\midrule
\method{} & 2.07 / 1.35 & 0.23 / 0.12 & \textbf{\boldmath$-2.07$} / \textbf{\boldmath$-1.10$} / \textbf{\boldmath$-0.24$} & $-0.61$ / \textbf{\boldmath$-0.46$} / $-0.08$ \\
\bottomrule
\end{tabular}
\caption{Geometry in the maps where distractors moved (D1 to D3, six scenes, three flights per cell).
\emph{Occupied} is the occupied share of the swept space at 0.5\,m or more from every surface, and \emph{floaters} the same share in the space that no distractor entered.
\emph{Excess} is the occupied share of the swept space minus that of its matched control, for the bands 10 to 30\,cm / 30 to 50\,cm / 0.5\,m or more.
A dash marks a method that keeps no native map.
$\dagger$ indicates methods that use the scene box.}
\label{supp:tab:ghosts}
\end{table*}

Table~\ref{supp:tab:encounters} follows every interval in which a distractor comes within 1.5\,m of a drone.
A motion that would meet the future position of a distractor never starts, so a moving drone never touches one, whichever method flies it.
Between 12 and 46\% of the encounters of a method end in a contact, and every contact happens while the drone stands still.

\method{} loses the least time per encounter: a refused proposal costs it one decision slot (Sec.~\ref{supp:sec:time_split}), so it is in motion during three quarters of an encounter, while the blocking methods move during half of it or less.
For most blocking methods, the share of the time at rest is about the same inside and outside an encounter, so the time that they lose there reflects how much they stand still in general.
In the words of the main paper, there is ``no method that reliably steers its proposals away from distractors''; what differs between the methods is the time that a refused proposal costs.

\subsection{Residue in the Maps}
\label{supp:sec:residue}

Image scores on the views that distractors pass through average over whole views, and a person or an object that a map retains fills only a few percent of such a view.
We therefore measure in 3D how much of the space that distractors moved through a map fills.

\paragraph{Measure.}
We voxelize every scene at 5\,cm, and a voxel is \emph{occupied} if the Gaussians of a map make it opaque.
The \emph{swept space} holds the navigable voxels that lie inside the body of a distractor at any time of the flight and that the camera of the flight has looked into.
The first measure is the occupied share of the swept space at 0.5\,m or more from every static surface, where occupied space is a free-standing object, next to the same share in the space that no distractor entered, which is the level of ordinary floaters of the map.
Closer to a surface, the occupancy of a map also contains reconstruction noise, so the second measure, the \emph{excess}, subtracts the occupied share of a \emph{matched control}: the navigable voxels that no distractor entered at the same distance to the nearest surface, at the same heights, and within 2\,m of the swept footprint.
All shares are pooled over the flights of a method at D1 to D3.

\paragraph{Results.}
The native map of \method{} has floaters spread over the free space, and they are not tied to where distractors moved.
Where they moved, its occupied share (2.07\%) is close to its level of floaters (1.35\%), and its excess over the matched control, pooled over the flights, is at or below zero in every band (Table~\ref{supp:tab:ghosts}).
The maps of ActiveGS and TRACE, which are built from ground-truth poses and depth, are the reverse: nearly free of floaters, they hold 28 and 36 times that level where distractors moved.
Views of the native map of \method{} therefore show noise but no people or objects (Fig.~\ref{supp:fig:native_maps}); its floaters are taken up in Sec.~\ref{supp:sec:limits}.
With the common backend, the images of \method{}, MAGICIAN, and R3CON leave the least behind, and Sec.~\ref{supp:sec:abl_weights} isolates the effect of the reliability weights.

\section{\method{} Details}
\label{supp:sec:method}

This section documents how a flight of \method{} starts, how its two loops are timed, how candidates and rooms are chosen, and its constants (Table~\ref{supp:tab:params}).
\method{} receives a monocular camera and an IMU with their calibration, and it knows what the platform declares about the drone: the body radius, the maximum speed, the turn rates, and the pitch range.
It is given no camera poses, no depth, and no knowledge of the scene, that is, no box, no floor or ceiling height, and no room layout.

\begin{figure*}[t]
\centering
\includegraphics[width=\textwidth]{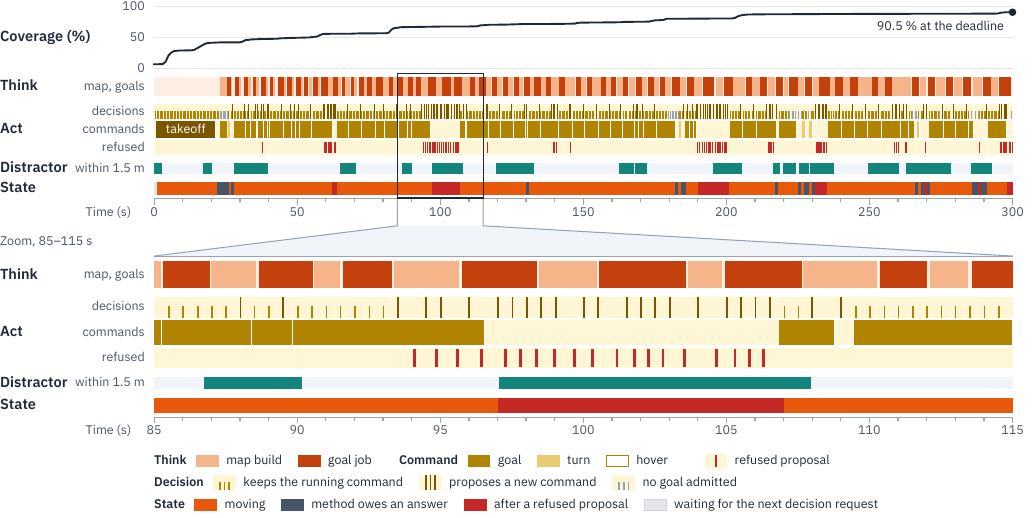}
\caption{One flight of \method{} on its time axis (\texttt{apartment\_1}, D3), with a zoom of 85 to 115\,s below. From top to bottom: the coverage of the flight; the Think loop with its map builds and goal jobs; the Act loop with its decisions at 2\,Hz, where a short tick keeps the running command, a tall tick proposes a new one, and a gray tick admits no goal, its commands, and the proposals that the safety check refused; the intervals with a distractor within 1.5\,m; and the state of each second.}
\label{supp:fig:timeline}
\end{figure*}

Figure~\ref{supp:fig:timeline} shows the two loops in one flight.
The Think loop never pauses while the drone flies, and the Act loop answers every decision request, so the drone rarely waits for either.

\subsection{Perception and Flight Start}
\label{supp:sec:method_perception}

\paragraph{Components.}
The estimator is the dense visual--inertial bundle adjustment of VIGS-SLAM~\cite{zhu2026vigsslam} with the feature-consistency reliability of DROID-W~\cite{li2026droidw}; the reliability weights act on the visual residuals and leave the inertial terms unchanged.
The monocular geometry model is MoGe-2~\cite{wang2025moge2}.
Its depth map is scaled to the depth of the estimator by the median ratio of the two, and pixels on which the two still disagree are discarded.
Perception hands the planner completed, immutable revisions of the poses, the depths, and the map, so every decision is taken on a consistent state whose age is known.

\paragraph{Flight start.}
A monocular camera gives no metric scale, so \method{} first makes the scale observable from the IMU.
It flies a vertical stroke over the start, up, down, and up again, while the camera turns once through a full circle; the stroke is vertical because flying forward or sideways is not safe while distances are not yet known in meters.
The stroke counts against the 300\,s budget: it ends after 21.5\,s, and the first goal job starts at 25.5\,s.
If the first stroke does not start, the system flies a lower one, which happens under the low ceiling of \texttt{17DRP5sb8fy} and costs half a second.
If the estimator rejects its first initialization, a second stroke gives it another attempt, which happens in every flight in \texttt{interior\_0637}; planning then starts at about 47\,s.
During the flight the system turns at half of the rate that the drone allows, because fast rotation with little parallax is where monocular tracking degrades.

\subsection{Planning Map and Rooms}
\label{supp:sec:method_map}

\paragraph{No scene bounds.}
The voxel model of the main paper is allocated on a fixed canvas around the start pose.
The canvas is storage and not knowledge: it is the same in every scene and does not say where the scene ends, although its top caps the height to which \method{} can plan (Sec.~\ref{supp:sec:limits}).
Unknown space below the floor, above the ceiling, or behind the walls is reached by rays through gaps in the estimated surfaces, can never be observed, and would hold the utility of a goal forever.
This is why the explore set is defined from observed free space and unknown volume as such is not rewarded; Sec.~\ref{supp:sec:prior} measures what happens otherwise.

\paragraph{Rooms.}
The free space is segmented into rooms by a rule on vertical columns: the floor plan is the set of columns that are mostly free, and narrow passages between its regions, such as doors, separate rooms.
Rooms keep their identity across revisions, and each room $\rho$ has a \emph{need} $n_\rho$, the number of explore-set voxels in its columns.

\subsection{Think Loop: Timing, Candidates, and Rooms}
\label{supp:sec:method_think}

\paragraph{Timing.}
A goal job takes about 2\,s and never reached its limit of 8\,s, and a new list of view goals arrives every 4.3\,s in the median.
The 0.6\% of the jobs that did not finish were almost all cut by the end of the flight.

\paragraph{Candidates.}
Of the twelve candidate positions of a job, up to eight lie in the current room: four positions chosen by farthest-point sampling on its floor plan, each at two heights, the current flight height and a low view near the floor.
The others are farthest points outside the current room, and any remaining slots are filled by the same sampling in 3D over all reachable free voxels, which keeps the list from running empty in a hall that the room rule sees as one room.

\paragraph{View utility.}
The utility $U(v)$ of the main paper is evaluated in a panorama at $v$.
Renderability is computed from the geometry of the past views and needs no optimization per candidate, which keeps a job within seconds.

\paragraph{Room focus.}
The weight $m(v)$ of the main paper serves a design aim, to finish a room before leaving it: candidates in the room that the loop currently focuses on are weighted up and candidates in a finished room down, with the values of Table~\ref{supp:tab:params}.
Section~\ref{supp:sec:abl_planner} measures what this preference contributes.

\paragraph{Ranking.}
The six candidates with the highest weighted utility receive a planned route and are ranked by the gain per time $s(v)$ of the main paper, and the others keep the order of their weighted utility.
The path gain $N_{\mathrm{path}}$ counts the explore-set voxels that come into view at the beginning of the route.
Along a route, the yaw is chosen per route sample to balance two aims, keeping the path ahead in view and bringing new explore-set voxels into view, so the camera looks where it is going, which also supplies the estimator with parallax.
A view goal is valid for a few seconds and does not move the drone by itself: only the Act loop issues motion.

\subsection{Act Loop: Route Search and Motion Continuity}
\label{supp:sec:method_act}

\paragraph{Evidence grid.}
The depth model of the evidence grid runs as a second instance in its own process on the latest frames, and the grid uses its surface hits at short range, where monocular depth is most reliable.

\paragraph{Route search.}
The route to a goal is searched on the free voxels of the planning map, each connected to its 26 neighbors.
A voxel is usable only if the drone body centered there keeps the clearance $r$ to the occupied cells of the evidence grid and lies clear of the floor, where $r$ is the declared body radius with its contact margin plus a margin of the loop.
Among the usable voxels the search prefers clearance, with a higher cost for steps close to occupied cells.
These costs are finite, so a doorway that is the only way is still taken.
The route that is found is tested along its whole length, and if a stretch fails, its edges are closed and the search repeats.

\paragraph{Decisions.}
The loop answers a request in a median of 0.04\,s, so the drone does not wait for it, and three of four answers keep the running command.

\paragraph{Motion continuity.}
The three motion-continuity rules are Leaving, Release, and Set aside (Sec.~\ref{sec:method_act}).
The occupied cell that Leaving responds to is most often a spurious cell in free space, otherwise a cell just in front of a surface that the drone has stopped beside, or one on a passing distractor.
A leaving motion must not fall below its distance at the start, nor noticeably below the largest distance that it has reached, and the monitor of a running trajectory applies the same rule.
The drone may thus back away from evidence that it is already too close to, but it never comes closer to it than where it started.

\subsection{Constants and Inherited Components}
\label{supp:sec:method_scope}

\begin{table*}[t]
\centering
\footnotesize
\setlength{\tabcolsep}{4pt}
\begin{minipage}[t]{0.49\textwidth}
\centering
\begin{tabular}[t]{@{}p{0.50\linewidth}p{0.46\linewidth}@{}}
\toprule
\multicolumn{2}{@{}l}{\emph{Perception and start}} \\
Seeding threshold $w_{\min}$ & 0.5 \\
Depth disagreement discarded & above 10\% \\
Takeoff stroke & up 1.0\,m, down to 0.4\,m, up, end 0.4\,m above the start \\
Lower stroke & peak 0.7\,m \\
Turn during the stroke & $360^\circ$ at up to $20^\circ$/s \\
Turn rate in flight & up to $30^\circ$/s \\
\midrule
\multicolumn{2}{@{}l}{\emph{Planning map}} \\
Voxel size & 0.2\,m \\
Free-ray range & 5\,m \\
Canvas & $40\times40\times8$\,m around the start \\
Floor / ceiling & 10th / 90th percentile \\
\midrule
\multicolumn{2}{@{}l}{\emph{Think loop}} \\
Configured interval of goal jobs & 3\,s \\
Limit of a goal job & 8\,s \\
Validity of a goal list & 8\,s \\
Candidates per job & 12, at least 0.3\,m from the floor and the \mbox{ceiling} \\
Candidates in the current room & up to 8 \\
Low view & 0.65\,m above the floor \\
Weight $\lambda$ & 1000 \\
Need of an unfinished room & at least 50 voxels \\
\bottomrule
\end{tabular}
\end{minipage}\hfill
\begin{minipage}[t]{0.49\textwidth}
\centering
\begin{tabular}[t]{@{}p{0.50\linewidth}p{0.46\linewidth}@{}}
\toprule
\multicolumn{2}{@{}l}{\emph{Think loop (continued)}} \\
Focus changes to a room with & 1.5 times the need \\
Focus released if the need falls & by less than a tenth in 30\,s \\
Room weights $m(v)$ & focus 5, finished 0.2, other 1 \\
Routes planned per job & six best candidates \\
Path gain $N_{\mathrm{path}}$ & first 0.75\,m of the route \\
Yaw samples along a route & every 0.5\,m \\
Pitch of a goal view & $[-35^\circ,+23^\circ]$ \\
\midrule
\multicolumn{2}{@{}l}{\emph{Act loop}} \\
Depth stream & up to 5\,Hz \\
Evidence grid & 0.1\,m cells, hits up to 2.5\,m \\
Clearance $r$ & $0.155+0.05$\,m \\
Height above the floor & at least 0.5\,m \\
Cost of a step near an obstacle & $\times4$ within 0.1\,m, $\times2$ within 0.3\,m \\
Repeated searches & at most four per goal \\
Trajectory & 0.1\,s steps, 0.5\,m/s$^2$, 6\,s horizon \\
Handover & below 2.5\,s remaining \\
Monitor window & next 2.5\,s \\
Leaving & tolerance 1\,cm, clear within 0.5\,m \\
Grace for a goal in another room & 10\,s \\
\bottomrule
\end{tabular}
\end{minipage}
\caption{Constants of \method{}, the same in every scene and at every dynamic level.}
\label{supp:tab:params}
\end{table*}

The view utility is the renderability of R3CON with its panoramic evaluation, and the estimator and the depth model are those of Sec.~\ref{supp:sec:method_perception}.
What this work adds is the system around these components, which makes them fly on a live clock without poses, depth, or scene bounds: the explore set, the ranking of view goals by gain per time, and an Act loop that admits and monitors goals on monocular obstacle evidence, which forgets what has moved away.

\begin{table*}[t]
\centering
\footnotesize
\setlength{\tabcolsep}{5pt}
\begin{tabular}{@{}lccccc@{}}
\toprule
Ablation & Coverage (points) & PSNR (dB) & Native map (dB) & Path (m) & Refused (points) \\
\midrule
Ground-truth poses and depth & $+1.2$ (1.4) & $-0.02$ (0.34) & $+2.89$ (0.34) & $+2.4$ & $-2.7$ \\
\midrule
Explore set: every unexplored voxel & $-1.9$ (1.4) & $-0.23$ (0.30) & $-0.06$ (0.23) & $+0.9$ & $-1.4$ \\
Ranking by utility alone & $-0.4$ (1.1) & $+0.14$ (0.27) & $+0.22$ (0.20) & $+6.3$ & $+0.3$ \\
Neutral room weights & $-1.8$ (1.6) & $-0.33$ (0.40) & $-0.17$ (0.27) & $+0.5$ & $-2.3$ \\
All three replaced together & $-4.9$ (2.1) & $-1.40$ (0.53) & $-0.63$ (0.42) & $+0.0$ & $+3.6$ \\
Every room preference removed & $-0.2$ (1.4) & $-0.32$ (0.39) & $-0.12$ (0.26) & $+4.2$ & $-3.4$ \\
\midrule
Motion-continuity rules removed & $-6.8$ (2.5) & $-1.88$ (0.59) & $-0.80$ (0.38) & $-9.4$ & $+30.1$ \\
\midrule
Reliability weights not applied & $-0.1$ (1.3) & $-0.30$ (0.30) & $+0.03$ (0.20) & $+2.2$ & $-0.4$ \\
\bottomrule
\end{tabular}
\caption{Ablations of \method{} on the six scenes at D0 and D3 with three repeats. Each value is the mean difference between the flight of an ablation and the flight of \method{} in the same scene, level, and repeat over 36 pairs, with the standard error in parentheses. \emph{PSNR} is that of the common backend, \emph{Native map} the native map at the deadline, and \emph{Refused} the share of checked motions that the safety check refused, pooled over the flights.}
\label{supp:tab:ablation}
\end{table*}

\section{\method{} Ablations and Limitations}
\label{supp:sec:inside}

Table~\ref{supp:tab:ablation} lists the eight ablations of \method{}, and this section reads them by question.
Every experiment changes one part of the system and is flown on all six scenes at D0 and D3 with three repeats, and each of its flights is paired with the flight of \method{} in the same scene, level, and repeat.
The ablation flights follow the rules of Sec.~\ref{supp:sec:exp_setup}.

\subsection{Cost of Estimated Poses and Depth}
\label{supp:sec:abl_sensing}

On the 36 flights of \method{} at D0 and D3 that the ablations are paired with, the native map at the deadline lies 5.4\,dB below the common backend on the same images.
With ground-truth poses and depth, the native map gains 2.9\,dB, in 34 of 36 pairs, while the collected images stay as good, so more than half of the gap is estimation error.
The rest is optimization that the online map has not done by the deadline: with given inputs, the refinement after the deadline lifts the native map to 22.2\,dB, above the 21.3\,dB of the common backend.

\subsection{View Planner}
\label{supp:sec:abl_planner}

No single component of the view planner moves the scores beyond the spread of repeated flights: not the explore set, not the ranking by gain per time, and not the room weights.
The same holds when every preference for rooms is removed at once, in the candidates, the weights, and the commitment to a goal.
Replacing the explore set, the ranking, and the room weights together does move them.
Coverage then falls by 4.9 points and the PSNR of the common backend by 1.4\,dB, and this ablation is lower in 10 of the 12 cells of scene and level on both measures.
The components thus back each other up, and the view planner contributes as a whole.
Ranking by utility alone, without the path gain and the flight time, lengthens the path by 6.3\,m at unchanged coverage, so the time term saves flight and not surface.

\subsection{Motion-Continuity Rules}
\label{supp:sec:abl_rules}

Without the three rules, 7 of 36 flights fly only 10 to 30\,m (Sec.~\ref{sec:exp_ablation}).
In these flights the safety check refuses more than 80\% of the proposals, because a goal whose command never started is issued again at every decision.
No flight with the rules does this, and in the other 29 pairs the rules still add 1.7 points of coverage.
The loss without the rules is the same at D0 and at D3, so the rules do not depend on distractors: they keep a flight from being lost.

\subsection{Reliability Weights}
\label{supp:sec:abl_weights}

In closed loop, fitting the reliability weights without applying them changes no score beyond the spread of repeated flights.
Averages over flights cannot isolate what the weights do to a map, since two flights never meet the same distractors at the same places.
We therefore replay four recorded flights at D3 from two scenes through the estimator and the mapper twice, with the weights applied and not applied.
With the weights, the native map is higher on all four recordings, by 0.25\,dB on average, and it holds less geometry in front of the surface where distractors passed: the rendered depth is more than 0.3\,m too short on 32.5\% of the pixels that a distractor covered, against 39.2\% without the weights.
In \texttt{apartment\_1}, the occupied share of the swept space far from surfaces (Sec.~\ref{supp:sec:residue}) is 1.2 to 1.3\% without the weights, a few blobs of the size of a person along the routes, and 0.2 to 0.3\% with them, which is the level of the rest of the free space.
In \texttt{17DRP5sb8fy} the difference is small.
In \texttt{apartment\_1}, the weights thus keep such blobs out of the map, an effect that scores of whole images hardly register.

\subsection{Accuracy per Scene}
\label{supp:sec:accuracy}

\begin{table}[t]
\centering
\footnotesize
\setlength{\tabcolsep}{5pt}
\begin{tabular}{@{}lccc@{}}
\toprule
 & Pose & \multicolumn{2}{c}{Native map (dB)} \\
\cmidrule(lr){3-4}
Scene & (cm) & deadline & refined \\
\midrule
\texttt{apartment\_1} & 5.1 & 20.76 & 23.37 \\
\texttt{17DRP5sb8fy} & 3.9 & 15.05 & 17.33 \\
\texttt{skokloster-castle} & 6.8 & 17.98 & 19.64 \\
\texttt{interior\_0637} & 9.3 & 12.93 & 15.53 \\
\texttt{interior\_0007} & 22.3 & 14.28 & 15.32 \\
\texttt{interior\_0044} & 14.6 & 14.76 & 15.83 \\
\midrule
All six & 10.3 & 15.96 & 17.84 \\
\bottomrule
\end{tabular}
\caption{Accuracy of \method{} per scene: the RMSE of its keyframe poses, and the PSNR of its native map at the deadline and after the refinement.}
\label{supp:tab:accuracy}
\end{table}

The keyframe poses of \method{} are accurate to 4 to 7\,cm in the mesh scenes and less accurate in the 3DGS scenes, whose glossy floors and mirror walls make pose estimation harder (Table~\ref{supp:tab:accuracy}).
It shows no trend with the dynamic level: the means of the levels differ by less than the three flights of a cell do among themselves, so we see no effect of the distractors on the poses.
The native map follows the poses, and the refinement after the deadline adds 1.0 to 2.6\,dB in every scene.

\subsection{Limitations}
\label{supp:sec:limits}

\method{} rarely looks up.
Its goal views are pitched by at most $+23^\circ$ and its planning map ends 3.9\,m above the start, so the upper half of a scene with a high ceiling is observed only in passing (Sec.~\ref{supp:sec:per_scene}).
The metric initialization can fail at the start: in \texttt{interior\_0637}, four flights accepted a wrong scale and did not take off, while none of the 36 flights with given poses and depth failed this way.
The native map of \method{} has more floaters in free space than most maps that are built with ground-truth poses (Table~\ref{supp:tab:ghosts}).

\section{Additional Qualitative Results}
\label{supp:sec:qual}

\begin{figure*}[p]
\centering
\includegraphics[width=\textwidth]{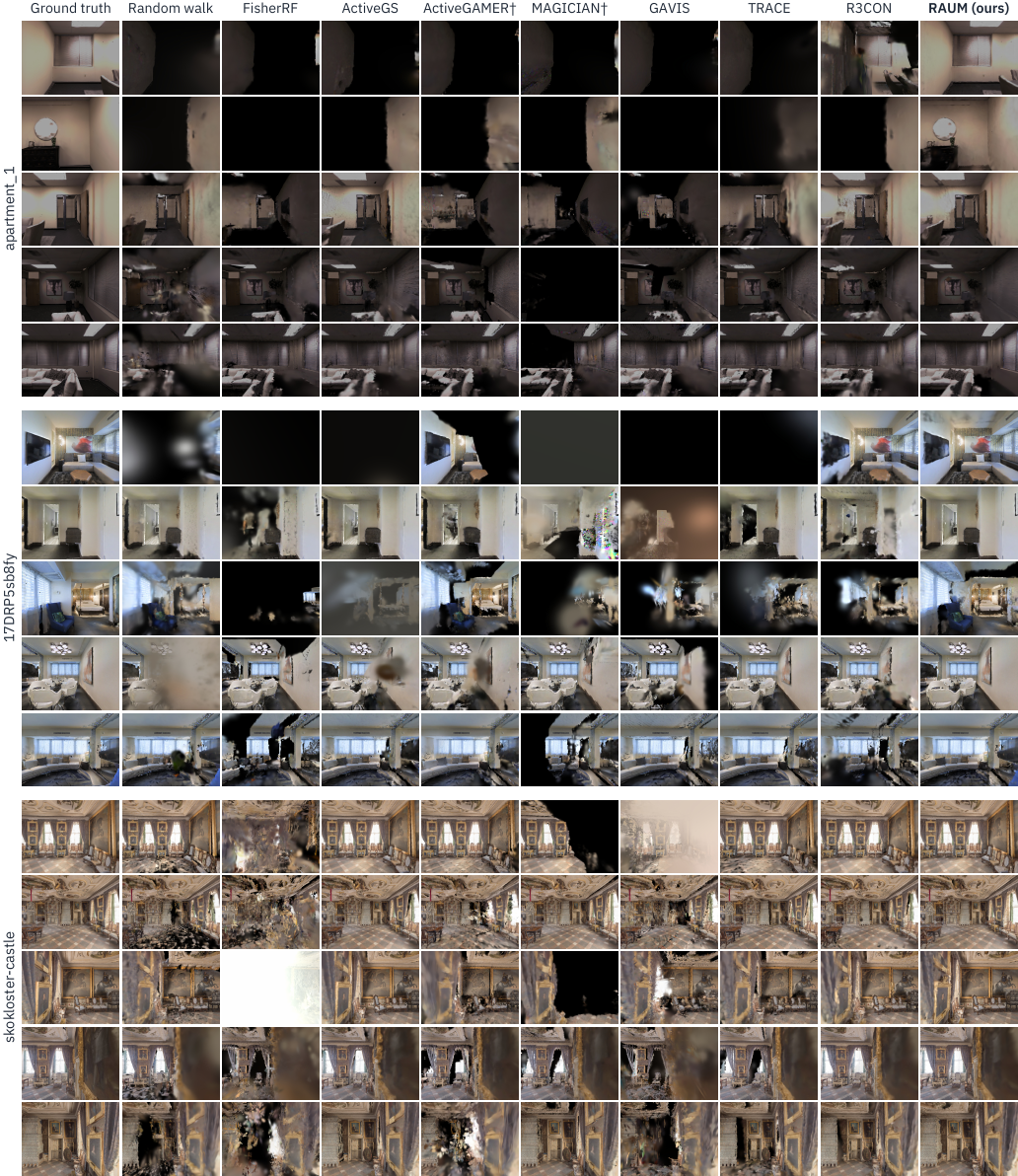}
\caption{\textbf{Common backend, mesh scenes.}
Five held-out views at D3 each of \texttt{apartment\_1}, \texttt{17DRP5sb8fy}, and \texttt{skokloster-castle}, one per row.
Columns: ground truth and the nine methods. Black regions were never observed. $\dagger$ indicates methods that use the scene box.}
\label{supp:fig:qual_common_a}
\end{figure*}

\begin{figure*}[p]
\centering
\includegraphics[width=\textwidth]{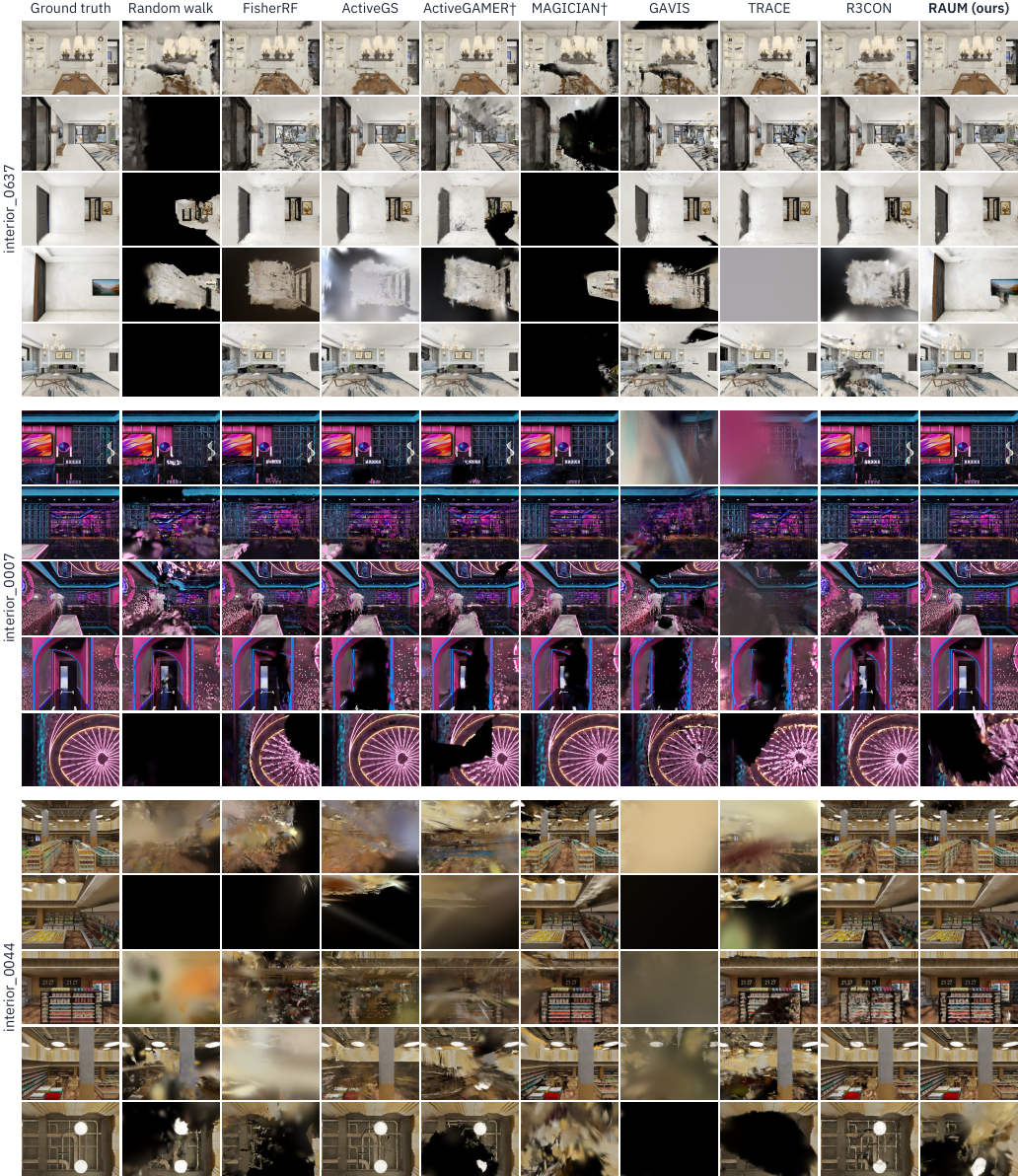}
\caption{\textbf{Common backend, 3DGS scenes.}
Five held-out views at D3 each of \texttt{interior\_0637}, \texttt{interior\_0007}, and \texttt{interior\_0044}, in the layout of Fig.~\ref{supp:fig:qual_common_a}. $\dagger$ indicates methods that use the scene box.}
\label{supp:fig:qual_common_b}
\end{figure*}

\begin{figure*}[p]
\centering
\includegraphics[width=0.93\textwidth]{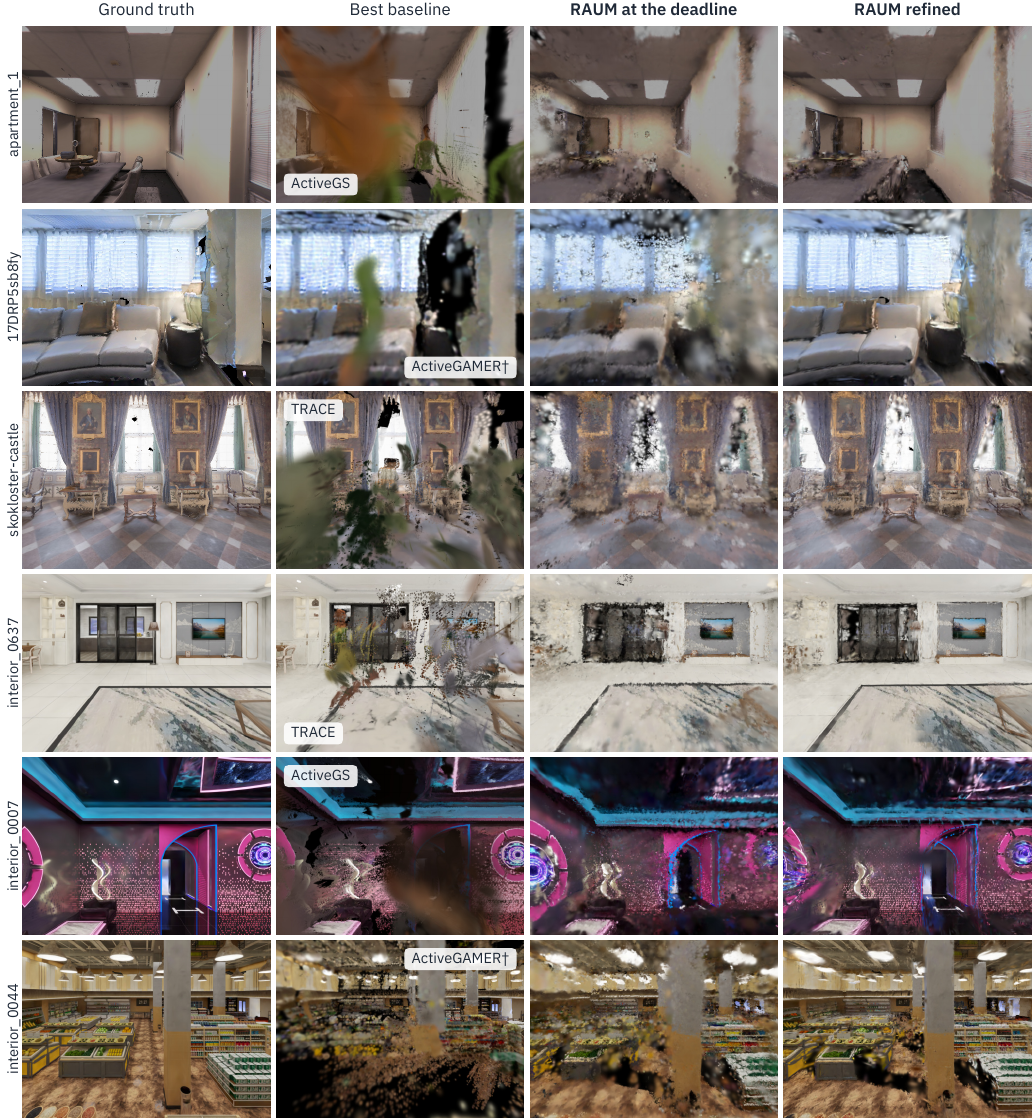}
\caption{\textbf{Native maps in all six scenes.}
Held-out views at D3 from the native maps, one row per scene.
Columns from left to right: ground truth, the baseline map with the highest PSNR on the view with the name of its method, \method{} at the deadline, and \method{} after the refinement.
Unlike \method{}, the baseline maps are built with ground-truth poses and depth. $\dagger$ indicates methods that use the scene box.}
\label{supp:fig:native_maps}
\end{figure*}

Figures~\ref{supp:fig:qual_common_a} and~\ref{supp:fig:qual_common_b} show held-out views at D3 of the common backend for all nine methods, chosen among the cube views that the routes of the distractors pass through and on which \method{} has the highest PSNR of the nine methods; the averages over all cube views are in Table~\ref{supp:tab:per_scene_psnr}.
The last row of \texttt{interior\_0007} and of \texttt{interior\_0044} is a failure case, an upward view under a high ceiling.
Figure~\ref{supp:fig:native_maps} shows native maps in every scene, at other camera positions than in the main paper: in rows 1 to 5, the baseline map holds residue of distractors, smears where people and objects passed, which the maps of \method{} do not hold, and the last row, in \texttt{interior\_0044}, shows floaters and holes and no recognizable distractor.

\clearpage